\documentclass[11pt,a4paper]{article}
\ifdefined\pdfinfoomitdate\pdfinfoomitdate=1\fi
\ifdefined\pdfsuppressptexinfo\pdfsuppressptexinfo=15\fi
\ifdefined\pdftrailerid\pdftrailerid{}\fi
\usepackage[margin=1in]{geometry}
\usepackage[utf8]{inputenc}
\usepackage[T1]{fontenc}
\usepackage{lmodern}
\usepackage{microtype}
\usepackage{amsmath,amssymb}
\usepackage{booktabs,tabularx}
\usepackage[skip=5pt]{caption}
\usepackage{graphicx}
\usepackage{natbib}
\usepackage[table]{xcolor}

\usepackage{enumitem}
\usepackage{placeins,float,xurl}
\usepackage[colorlinks=true,linkcolor=blue!60!black,citecolor=blue!60!black,urlcolor=blue!60!black]{hyperref}
\hypersetup{pdftitle={MedRule: Rethinking rule-based medical image analysis in the era of large language models},pdfauthor={Chulong Zhang, Chenghao Qiu, Feiyang Du, Zhenyu Yang}}
\newcommand{\doi}[1]{\href{https://doi.org/#1}{\nolinkurl{doi:#1}}}
\newcommand{\paperTitle}{MedRule: Rethinking rule-based medical image analysis\\in the era of large language models}
\newcommand{\lead}[1]{\par\smallskip\noindent\textbf{#1}\enspace}
\newcommand{\paperAuthors}{Chulong Zhang\textsuperscript{1}\quad
  Chenghao Qiu\textsuperscript{2}\quad
  Feiyang Du\textsuperscript{3}\quad
  Zhenyu Yang\textsuperscript{3,4,\textasteriskcentered}}
\newcommand{\paperAffiliations}{\textsuperscript{1}Department of Health Technology and Informatics,\\
  The Hong Kong Polytechnic University, Hong Kong SAR, China\\[1.5pt]
  \textsuperscript{2}Department of Mathematics, City University of Hong Kong, Hong Kong SAR, China\\[1.5pt]
  \textsuperscript{3}Duke Kunshan University\qquad
  \textsuperscript{4}Westlake University}
\newcommand{\paperCorrespondence}{\textsuperscript{\textasteriskcentered}Corresponding author:
  Zhenyu Yang (\href{mailto:zy84@duke.edu}{zy84@duke.edu})}
\newcommand{\authorBlock}[2]{{#1\paperAuthors\par}\vspace{5pt}
  {#2\paperAffiliations\par}\vspace{4pt}
  {\footnotesize\paperCorrespondence\par}}
\begin{document}
\begingroup\centering
{\LARGE \paperTitle\par}
\vspace{11pt}
\authorBlock{\large}{\small}
\endgroup
\medskip
\pdfbookmark[0]{Main article}{mainarticle}

\begin{abstract}
Classical medical image classifiers typically learn from a fixed set of measurements. We investigated whether large language models (LLMs) could design the measurements themselves and produce classical predictors competitive with modern neural networks. In MedRule, agents use whole images and class labels to revise both feature extraction code and statistical classifiers. The resulting programs run without an LLM or a neural feature extractor. We compared open-ended and hypothesis-driven searches, with separate sessions at limits of 5, 12 and 50 rounds of development feedback. We locked 190 prediction sets across seven source and three external cohorts before scoring. On two new internal holdouts, the 50-round open-ended programs achieved areas under the receiver operating characteristic curve (AUROCs) of 0.882 for melanoma on dermoscopy and 0.770 for SARS-CoV-2 PCR positivity on chest CT. The highest test AUROCs among networks trained from scratch were 0.874 and 0.763, respectively. The best average precision (AP) among these networks exceeded that of the corresponding program on both tasks. The five-round open-ended programs exceeded the development-selected fixed-feature classifiers on both AUROC and AP in all seven source cohorts. On external chest CT, the five-round open-ended and hypothesis-driven programs achieved AUROCs of 0.783 and 0.792, whereas transfer was weak for cardiac MRI. MedRule shows that LLMs can design competitive classical predictors while giving researchers explicit procedures for comparing color, spatial structure and motion.
\end{abstract}

\section{Introduction}
Classical medical image classification combines explicit measurements of an image with a statistical classifier. This approach builds on early clinical rule systems and computer-aided diagnosis \citep{mycin,doiCAD}. Texture analysis and radiomics have provided extensive descriptions of image intensity, morphology and spatial organization \citep{haralick,lambin,aerts,radiomicsGuide}. Standardization has made individual measurements more reproducible across implementations \citep{ibsi}. Designing a predictor still requires decisions about which structures to sample, what to measure and how to combine the measurements.

Deep learning optimizes image representations and decision functions jointly \citep{lecun,litjens}. It has become central to tasks ranging from segmentation to radiographic classification \citep{unet,chexpert}. In many comparisons, a neural network learns its representation from task data while a classical classifier receives a feature set specified before fitting. Such comparisons leave open how well classical methods could perform if the measurements themselves were revised in response to task data.

Automated feature construction has been investigated using genetic programming for medical images \citep{gpSkin}. More recently, large language models (LLMs) have been used to propose features for tabular prediction and to generate executable functions that can be revised in response to evaluation results \citep{caafe,funsearch}. Weng described a form of iterative program development termed \emph{heuristic learning} and reported the independent selection of Fisher vector encoding and ridge regression by two agents for image classification \citep{wengHL,wengCode,fisherVector}. In this setting, the LLM designs the prediction procedure during development. The resulting program can subsequently process new observations without invoking the LLM.

Medical applications of this approach differ in the information available to the agent and the components it can modify. Medical Heuristic Learning revises decision rules over structured clinical variables \citep{mhl}, and CPAgents constructs composite phenotypes from existing cardiac measurements \citep{cpagents}. In medical imaging, agents have been used to specify volumetric image operations, automate radiomics workflows and develop predictive models \citep{voxelprompt,maistro,amid}. NEURO-GUARD incorporates iterative refinement of retinal feature detectors into a hybrid system \citep{neuroguard}. In the ScaFE preprint, an LLM translated clinical assessment criteria into feature extraction code for scar photographs. On 40 images, a random forest using these features achieved higher mean cross-validated accuracy than the neural networks evaluated in that study \citep{scafe}.

The opportunity in medical imaging is to let an agent design the entire path from image sampling to classification. Evaluating that process requires distinguishing the feedback that guides design from evidence that the resulting program generalizes. Repeated feedback can favor sample-specific solutions \citep{adaptive,selectionBias}, and predictive image patterns can change across institutions \citep{zech,shortcut,badgeley}.

We developed MedRule to investigate whether agents given whole images and class labels can design classical predictors with discrimination comparable to that of neural networks trained on the same cases. A \emph{rule} here is an executable instruction for selecting, measuring or comparing image structures. We examined which measurements the agents devised, how their choices changed with the amount of development feedback, and how well the resulting predictors transferred to external cohorts.

\section{Methods}
\subsection{Study design}
\begin{figure}[!t]
\centering\includegraphics[width=\linewidth]{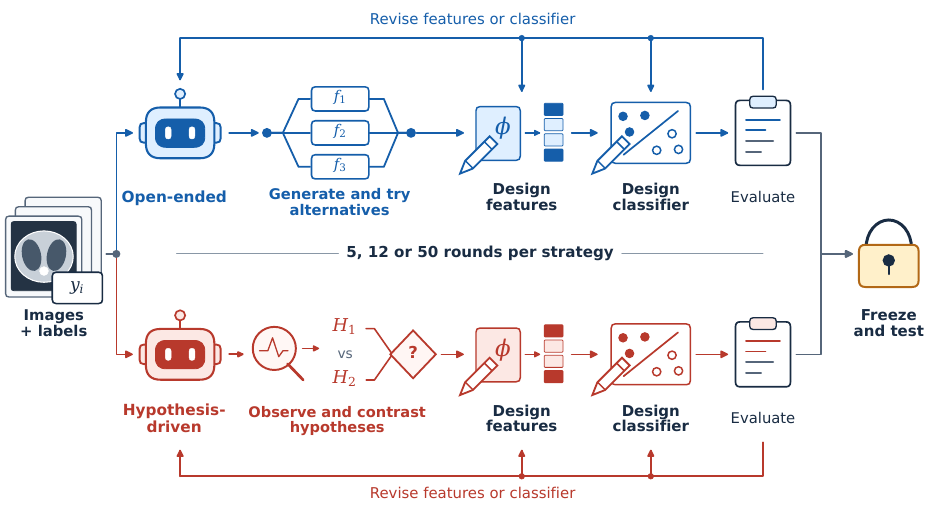}
\caption{Autonomous design of features and classifiers. The two strategies differ in how agents propose a measurement. After each round of feedback, either strategy can revise the sampling procedure, the measurements or the classifier. Each search freezes its own programs before joint evaluation.}
\label{fig:design}
\end{figure}

We studied ten public medical imaging cohorts retrospectively. Seven \emph{source cohorts} supplied data for developing predictors, and three external cohorts served exclusively for testing transfer. We crossed two design strategies, open-ended and hypothesis-driven exploration, with three limits on development feedback (5, 12 or 50 rounds). Each of the six independent searches retained one program for each source task, giving 42 task-specific programs (Fig.~\ref{fig:design}).

An agent could write new code to choose where to sample, what to measure and how to classify the measurements. A program $\mathcal P$ specifies a measurement map $\Phi$, a statistical readout $g$ and how to fit them. For an image $X$ with spatial or temporal sampling information $s$ where applicable, a frozen program produces
\begin{equation}
 z=\Phi_{\mathcal P^*,\widehat\eta}(X,s),\qquad
 \widehat p=g_{\mathcal P^*,\widehat\beta}(z).
 \label{eq:score}
\end{equation}
Here $z$ contains the measurements, $\widehat\eta$ denotes any training-derived reference values and $\widehat\beta$ denotes the fitted readout parameters. The star identifies the retained program. The output is a class score or a vector of class scores. The frozen code performs both measurement and classification independently of the design agent.

\subsection{Design strategies}
Investigators fixed the tasks, supervision, feedback protocol and comparison families. All six sessions used the same coding-agent configuration (GPT-6.3-Astra, ultra reasoning setting) and could delegate questions to specialist agents. The prompts allowed the same mathematical operations and classifiers but specified different ways to start a revision.

\lead{Open-ended search.} The agent could start from an image pattern, a mathematical analogy, a prediction error or an alternative way of fitting a classifier. It could implement a promising idea immediately, explore other representations and use the results to refine its explanation. The prompt asked the agent to consider which patterns were likely to remain informative under changes in acquisition or positioning.

\lead{Hypothesis-driven search.} The agent started from a regularity or failure in the training data. It was asked to propose two plausible explanations, specify how a measurement should respond differently under each and implement that comparison. The resulting observations informed whether to retain, simplify or replace the procedure.

\subsection{Development feedback}
Each source cohort had training, development and test partitions. Agents could repeatedly examine the training data and out-of-fold predictions. Each such prediction came from a model fitted to the other two folds of a fixed three-fold training partition. These observations informed program design; the separate test partition supplied the final estimate of discrimination.

For each round, a search committed one candidate per source task, including any unchanged candidates. The scorer returned only aggregate area under the receiver operating characteristic curve (AUROC) and average precision (AP) for each development set. The agent could revise a task while retaining or restoring a program for another. Let $\mathcal O_t$ denote training observations, $\mathcal F_t$ the aggregate development feedback and $\mathcal H_t$ the record of earlier choices. The design step is
\begin{equation}
 \mathcal P_{t+1}=\mathcal A(\mathcal P_t,\mathcal O_t,\mathcal F_t,\mathcal H_t).
 \label{eq:search}
\end{equation}
The agent $\mathcal A$ revises code in Eq.~\ref{eq:search}. Only the resulting measurement and prediction functions enter Eq.~\ref{eq:score}. One round provides feedback on all seven tasks, regardless of how many programs change.

Each session chose its final programs using training evidence, development scores and the rationale for each measurement. A session could restore a previous version or stop early. The hypothesis-driven search with a 50-round limit stopped at round 46 when its designers judged that further revisions would amount to tuning against repeated feedback. We use the assigned limit to identify each independent search throughout.

Two earlier open-ended runs received five and three development reports, respectively, before we discontinued them because fitting and inference used different feature construction code. The replacement sessions started afresh with instructions to share measurement code and fitted state across stages. The earlier runs used the same development sets and contributed no test predictions. We report their exposure separately from the six retained sessions.

\subsection{Images, outcomes and cohort partitions}
Table~\ref{tab:cohorts} gives the scoring unit and split for each task. Agents received the full available image field at a standardized resolution and class labels. They received no lesion boxes, manual masks, hand-selected slices, spatial labels, patient covariates or predefined feature list. The volume inputs preserved the through-plane dimension, and cardiac studies also preserved the time dimension.

\begin{table}[!htbp]
\caption{Cohort partitions and scoring units. The final column reports positive test units or the five retinal grade counts.}
\label{tab:cohorts}
\footnotesize\setlength{\tabcolsep}{2.5pt}
\begin{tabular*}{\linewidth}{@{\extracolsep{\fill}}llrrrr@{}}
\toprule
Cohort & Target and unit & Training & Development & Test & Positive / classes\\
\midrule
Shenzhen & TB findings, film & 423 & 106 & 133 & 67\\
PneumoniaMNIST & Pneumonia, film & 4,698 & 524 & 624 & 390\\
BreastMNIST & Malignancy, image & 545 & 78 & 156 & 42\\
RetinaMNIST & Retinopathy, image & 1,080 & 120 & 400 & 174/46/92/68/20\\
ACDC & Non-normal, patient & 79 & 20 & 50 & 36\\
\addlinespace[3pt]
ISIC 2020 & Melanoma, image & 22,948 & 3,455 & 6,723 & 129\\
STOIC2021 & PCR positive, patient & 1,400 & 200 & 400 & 241\\
\addlinespace[3pt]
Montgomery & TB findings, film & --- & --- & 138 & 58\\
Sunnybrook & Non-normal, patient & --- & --- & 45 & 36\\
RICORD & COVID-19, study & --- & --- & 227 & 110\\
\bottomrule
\end{tabular*}
\smallskip\par\footnotesize The three blocks are prior cohorts, new internal holdouts and external transfer. TB, tuberculosis; PCR, polymerase chain reaction. Transfer used the corresponding Shenzhen, ACDC and STOIC2021 programs. RICORD labels were defined by collection membership.
\end{table}

\lead{Previously used cohorts.} We fixed one outer split for Shenzhen chest radiographs \citep{chestTB}. The three MedMNIST tasks retained their published image partitions \citep{medmnist}. For exact matches, we gave priority to test, then development, then training, excluding ten lower-priority pneumonia entries and one breast entry. ACDC cine magnetic resonance imaging (MRI) retained its 100/50 patient boundary, with one overlapping entry excluded on the training side \citep{acdc}. We report these five previously studied cohorts separately because the blinding procedure applies to the current evaluation.

\lead{New internal holdouts.} We formed two new holdouts from publicly labelled data. For ISIC 2020 dermoscopy \citep{isic2020}, we grouped images linked by patient, known lesion or documented duplication before approximate 70/10/20 allocation. Scoring remained image based. For STOIC2021 chest CT \citep{stoic,stoicChallenge}, we split the 2,000 publicly labelled training examinations by patient, stratified by polymerase chain reaction (PCR) status, in the same proportions.

\lead{External transfer.} We applied the frozen Shenzhen programs to Montgomery radiographs \citep{chestTB}, the ACDC programs to Sunnybrook cine MRI \citep{sunnybrook} and the STOIC2021 programs to RICORD chest CT \citep{ricord}. Transfer preserved each source program, fitted state and score direction. Sunnybrook grouped three non-normal categories against normal and averaged the predictions for multiple stacks within each patient. RICORD compared the positive 1A and negative 1B collections.

\subsection{Baseline methods}
Table~\ref{tab:roster} lists the comparison methods. Fixed-feature classifiers show how well a common set of measurements supports prediction. Networks trained from scratch learn their representation from the same eligible cases as MedRule. A separate group of fine-tuned networks provides a reference for external image supervision.

\begin{table}[!htbp]
\caption{Baseline methods and number of configurations per cohort. The columns count models, not random seeds. For volume inputs, each slice-wise encoder processes every slice.}
\label{tab:roster}
\centering
\footnotesize\setlength{\tabcolsep}{4pt}\renewcommand{\arraystretch}{1.12}
\begin{tabularx}{\linewidth}{@{}>{\raggedright\arraybackslash}p{.235\linewidth}>{\raggedright\arraybackslash}Xrr@{}}
\toprule
Approach & Classifier or network & Planar & Volume\\
\midrule
\multicolumn{4}{@{}l}{\textit{Primary comparison: no external image weights}}\\[1pt]
Fixed features & Ridge regression, extremely randomized trees (Extra Trees), XGBoost & 3 & 3\\
\addlinespace[3pt]
2D from scratch & Light residual network, VGG-style network, ResNet-18, ConvNeXt V2 Atto, Swin V2-Tiny & 5 & ---\\
\addlinespace[3pt]
Native 3D from scratch & Volumetric light residual network, VGG-style network and ResNet-18; MedNeXt and Video Swin & --- & 5\\
\addlinespace[3pt]
Slice-wise from scratch & The same five 2D architectures with a shared encoder and learned slice aggregation & --- & 5\\
\midrule
\multicolumn{4}{@{}l}{\textit{Additional reference: ImageNet-1K initialization}}\\[1pt]
Full fine-tuning & ResNet-18, ConvNeXt-Tiny, Swin V2-Tiny; whole images for planar tasks and all slices for volumes & 3 & 3\\
\midrule
\multicolumn{2}{@{}l}{Total baseline configurations per cohort} & \textbf{11} & \textbf{16}\\
\bottomrule
\end{tabularx}
\end{table}

\lead{Fixed features.} We computed the same measurements for all three classifiers \citep{ridge,extraTrees,xgboost}. A spatial grid captured intensity, local variation, directional differences, gradients, Laplacian responses, mirror symmetry and contrast with the surrounding image. Color images contributed chromatic contrasts, volumes contributed through-plane differences, and cine MRI contributed temporal variation and harmonic amplitudes. The classifiers differed in how they combined this information.

\lead{Neural networks.} We adapted the planar architectures to the available image sizes \citep{vgg,resnet,convnextV2,swinV2}. For volumes, native 3D models learned across adjacent planes \citep{mednext,videoSwin}, whereas slice-wise models encoded each plane in 2D and aggregated the ordered features. Both approaches also combined information across phases in cine MRI. We added some modern and slice-wise comparators after partial development results were available. For the ImageNet-1K models we replaced the classification head and fine-tuned all layers \citep{imagenet,convnext,transfer}. Supplementary Section~S2 details the training procedures.

\subsection{Prediction lock and analysis}
We froze the scoring code and training-derived state for each program. Development cases remained separate from model fitting. The five-round open-ended programs used full-training fits, whereas the 50-round open-ended programs averaged three fold models per seed. We averaged class scores across three seed settings to obtain one prediction per case and configuration.

Testing the 42 retained programs on their source cohorts and applying 18 of them to external cohorts yielded 60 MedRule prediction sets. The six planar cohorts contributed 11 baseline configurations each and the four volumetric cohorts contributed 16 each, yielding 130 baseline sets. These included predictions sealed earlier for ridge regression, Extra Trees and the lightweight residual network on all ten cohorts. We locked all 190 sets before linking them to test outcomes in a single evaluation. Procedural separation within one computing account kept test outcomes out of the design and selection loop.

AUROC measures the ordering of positive and negative cases \citep{roc}. AP summarizes precision at successive gains in recall and is particularly informative when positives are rare \citep{pr}. We display the positive fraction of the evaluation set as a reference for AP. For breast ultrasound we scored malignancy as positive. For retinal grading we calculated each metric for each grade against the rest and averaged the five values with equal weight. The corresponding AP reference is the mean of the class prevalences, $1/5=0.200$.

We distinguish a \emph{reference model} from a \emph{test maximum}. For each source task we identified the model with the highest source development AUROC within each of three families: fixed features, networks trained from scratch and ImageNet fine-tuning. We used the same model for both metrics and for any external transfer. A test maximum instead describes the highest observed test score within a stated group and can come from a different model for each metric.

\FloatBarrier

\section{Results}
\subsection{Performance on the two new internal holdouts}
\begin{figure}[!htbp]
\centering\includegraphics[width=\linewidth]{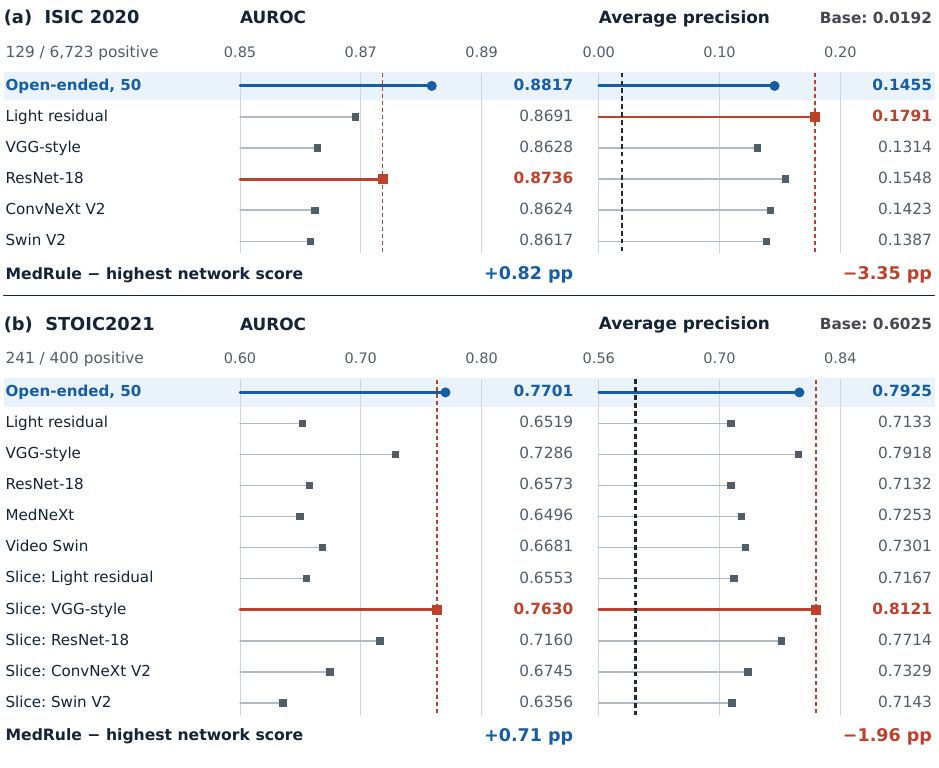}
\caption{New internal holdouts. Blue marks the 50-round open-ended program. In the average precision (AP) panels, dark dashed lines mark test prevalence (Base): 0.0192 for ISIC 2020 and 0.6025 for STOIC2021. Red marks the highest observed score among networks trained from scratch for each metric. Differences in percentage points (pp) use unrounded scores. Slice indicates a planar encoder applied to every slice.}
\label{fig:holdouts}
\end{figure}

The 50-round open-ended search yielded two distinct solutions: an analysis of color and texture for dermoscopy and a description of three-dimensional density patterns for chest CT. Both programs achieved slightly higher test AUROC than any network trained from scratch, while the highest network AP was greater on both tasks (Fig.~\ref{fig:holdouts}).

\lead{Melanoma on dermoscopy.} On ISIC 2020, the open-ended program achieved 0.8817 AUROC and 0.1455 AP, exceeding the development-selected VGG-style network on both metrics (0.8628 and 0.1314). Among networks trained from scratch, ResNet-18 had the highest test AUROC (0.8736) and the lightweight residual network had the highest AP (0.1791). Melanoma accounted for 129 of 6,723 test images. Among the six MedRule searches, the 50-round hypothesis-driven program achieved the highest AP (0.1539).

\lead{PCR positivity on chest CT.} On STOIC2021, the 50-round open-ended program achieved 0.7701 AUROC and 0.7925 AP. The independent five-round open-ended program achieved 0.7709 and 0.8089. The slice-wise VGG-style reference led the networks trained from scratch on both metrics (0.7630 and 0.8121). Its native 3D counterpart scored 0.7286 and 0.7918. Of the 400 test examinations, 241 were positive. All six MedRule programs exceeded the fixed-feature reference, ridge regression, in AUROC (0.703--0.771 versus 0.659) and AP (0.777--0.809 versus 0.727).

\subsection{How MedRule compared with individual baselines}
\begin{figure}[!htbp]
\centering\includegraphics[width=\linewidth]{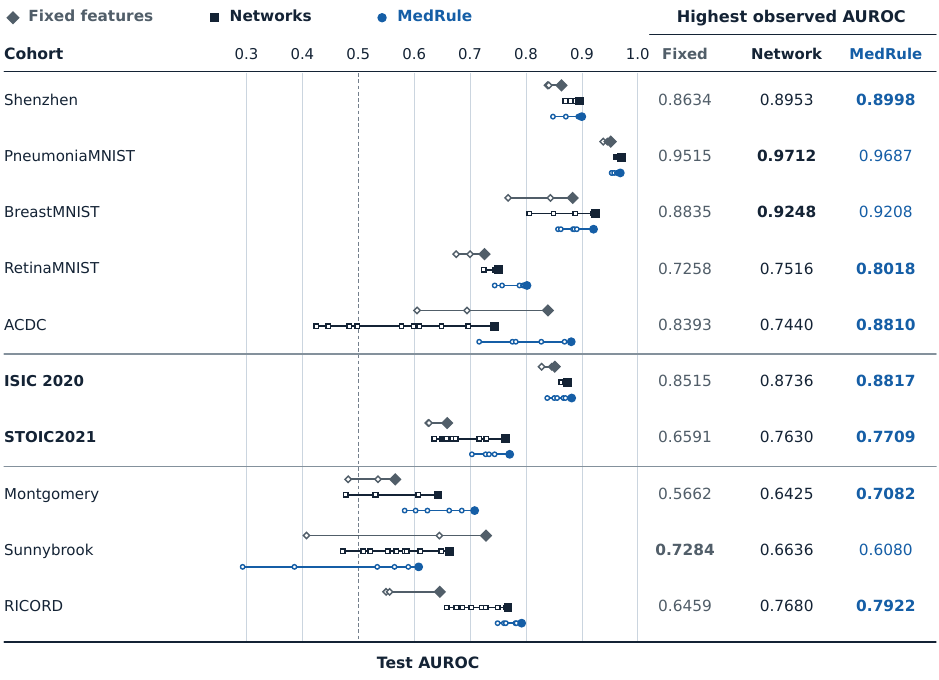}
\caption{Test AUROC across the 160 comparisons without external image weights. Each point is one configuration. Filled markers and the three numerical columns show each family's observed maximum; bold marks the largest of the three. The row groups separate previously used cohorts, new holdouts and external transfer.}
\label{fig:all}
\end{figure}

Table~\ref{tab:models} gives the scores for each configuration. Table~\ref{tab:references} identifies the reference models selected by development AUROC. Across all seven source tasks, the five-round open-ended programs achieved higher test AUROC and AP than the corresponding fixed-feature references. The relative performance of individual classifiers varied across imaging tasks (Fig.~\ref{fig:all}).

\begin{table}[p]
\centering
\captionsetup{font=small}
\caption{Test AUROC and AP for all 190 model--cohort pairs. Bold marks the highest unrounded score in each column among models trained without external image weights.}
\label{tab:models}
\fontsize{8.5}{10.2}\selectfont
\newcommand{\scorepair}[2]{\makebox[22pt][c]{#1}\hspace{6pt}\makebox[22pt][c]{#2}}
\setlength{\tabcolsep}{1.45pt}
\renewcommand{\arraystretch}{1.01}
\begin{tabular*}{\linewidth}{@{\extracolsep{\fill}}lcccccc@{}}
\toprule
\textbf{A. Planar inputs} & \textbf{Shenzhen} & \textbf{Pneumonia} & \textbf{Breast} & \textbf{Retina} & \textbf{ISIC 2020} & \textbf{Montgomery} \\
\cmidrule(lr){2-2}\cmidrule(lr){3-3}\cmidrule(lr){4-4}\cmidrule(lr){5-5}\cmidrule(lr){6-6}\cmidrule(lr){7-7}
\textit{AP reference} & \textit{0.504} & \textit{0.625} & \textit{0.269} & \textit{0.200} & \textit{0.019} & \textit{0.420} \\
Model & \scorepair{{\scriptsize AUROC}}{{\scriptsize AP}} & \scorepair{{\scriptsize AUROC}}{{\scriptsize AP}} & \scorepair{{\scriptsize AUROC}}{{\scriptsize AP}} & \scorepair{{\scriptsize AUROC}}{{\scriptsize AP}} & \scorepair{{\scriptsize AUROC}}{{\scriptsize AP}} & \scorepair{{\scriptsize AUROC}}{{\scriptsize AP}} \\
\midrule
\multicolumn{7}{@{}l}{\textit{Fixed features}}\\
Ridge regression & \scorepair{0.863}{0.834} & \scorepair{0.938}{0.950} & \scorepair{0.768}{0.616} & \scorepair{0.726}{0.374} & \scorepair{0.851}{0.098} & \scorepair{0.566}{0.554} \\
Extra Trees & \scorepair{0.839}{0.848} & \scorepair{0.946}{0.964} & \scorepair{0.883}{0.780} & \scorepair{0.675}{0.333} & \scorepair{0.828}{0.114} & \scorepair{0.535}{0.429} \\
XGBoost & \scorepair{0.841}{0.844} & \scorepair{0.952}{0.968} & \scorepair{0.844}{0.739} & \scorepair{0.700}{0.354} & \scorepair{0.846}{0.126} & \scorepair{0.482}{0.396} \\
\addlinespace[2.6pt]
\multicolumn{7}{@{}l}{\textit{From scratch: 2D}}\\
Light residual & \scorepair{0.871}{0.847} & \scorepair{0.961}{0.972} & \scorepair{0.888}{0.801} & \scorepair{0.749}{0.385} & \scorepair{0.869}{\textbf{0.179}} & \scorepair{0.531}{0.492} \\
VGG-style & \scorepair{0.879}{0.880} & \scorepair{\textbf{0.971}}{\textbf{0.978}} & \scorepair{\textbf{0.925}}{0.839} & \scorepair{0.752}{0.399} & \scorepair{0.863}{0.131} & \scorepair{0.642}{0.500} \\
ResNet-18 & \scorepair{0.869}{0.853} & \scorepair{0.961}{0.970} & \scorepair{0.919}{0.824} & \scorepair{0.725}{0.364} & \scorepair{0.874}{0.155} & \scorepair{0.607}{0.540} \\
ConvNeXt V2 Atto & \scorepair{0.888}{0.883} & \scorepair{0.965}{0.975} & \scorepair{0.806}{0.733} & \scorepair{0.745}{0.396} & \scorepair{0.862}{0.142} & \scorepair{0.530}{0.469} \\
Swin V2-Tiny & \scorepair{0.895}{0.876} & \scorepair{0.963}{0.973} & \scorepair{0.849}{0.726} & \scorepair{0.746}{0.394} & \scorepair{0.862}{0.139} & \scorepair{0.478}{0.425} \\
\addlinespace[2.6pt]
\multicolumn{7}{@{}l}{\textit{MedRule: strategy and feedback limit}}\\
Open-ended, 5 & \scorepair{0.896}{\textbf{0.899}} & \scorepair{0.963}{0.975} & \scorepair{0.921}{\textbf{0.857}} & \scorepair{0.795}{0.456} & \scorepair{0.867}{0.143} & \scorepair{0.685}{0.617} \\
Open-ended, 12 & \scorepair{0.894}{0.893} & \scorepair{0.969}{0.977} & \scorepair{0.884}{0.800} & \scorepair{\textbf{0.802}}{0.481} & \scorepair{0.838}{0.104} & \scorepair{\textbf{0.708}}{\textbf{0.651}} \\
Open-ended, 50 & \scorepair{0.897}{0.898} & \scorepair{0.964}{0.976} & \scorepair{0.891}{0.788} & \scorepair{0.796}{\textbf{0.491}} & \scorepair{\textbf{0.882}}{0.146} & \scorepair{0.583}{0.500} \\
Hypothesis-driven, 5 & \scorepair{0.871}{0.864} & \scorepair{0.954}{0.968} & \scorepair{0.857}{0.753} & \scorepair{0.744}{0.435} & \scorepair{0.851}{0.106} & \scorepair{0.603}{0.493} \\
Hypothesis-driven, 12 & \scorepair{\textbf{0.900}}{0.887} & \scorepair{0.953}{0.969} & \scorepair{0.862}{0.719} & \scorepair{0.757}{0.420} & \scorepair{0.871}{0.141} & \scorepair{0.624}{0.577} \\
Hypothesis-driven, 50 & \scorepair{0.848}{0.859} & \scorepair{0.958}{0.970} & \scorepair{0.886}{0.792} & \scorepair{0.788}{0.442} & \scorepair{0.856}{0.154} & \scorepair{0.663}{0.599} \\
\midrule
\multicolumn{7}{@{}l}{\textit{ImageNet-1K reference: 2D}}\\
ResNet-18 & \scorepair{0.908}{0.882} & \scorepair{0.971}{0.975} & \scorepair{0.889}{0.809} & \scorepair{0.814}{0.506} & \scorepair{0.794}{0.178} & \scorepair{0.806}{0.707} \\
ConvNeXt-Tiny & \scorepair{0.928}{0.926} & \scorepair{0.981}{0.983} & \scorepair{0.923}{0.890} & \scorepair{0.841}{0.538} & \scorepair{0.881}{0.182} & \scorepair{0.843}{0.797} \\
Swin V2-Tiny & \scorepair{0.904}{0.920} & \scorepair{0.977}{0.982} & \scorepair{0.909}{0.843} & \scorepair{0.850}{0.545} & \scorepair{0.879}{0.227} & \scorepair{0.747}{0.697} \\
\bottomrule
\end{tabular*}
\par\vspace{9pt}
\begin{tabular*}{\linewidth}{@{\extracolsep{\fill}}lcccc@{}}
\toprule
\textbf{B. Volumetric inputs} & \textbf{ACDC} & \textbf{STOIC2021} & \textbf{Sunnybrook} & \textbf{RICORD} \\
\cmidrule(lr){2-2}\cmidrule(lr){3-3}\cmidrule(lr){4-4}\cmidrule(lr){5-5}
\textit{AP reference} & \textit{0.720} & \textit{0.603} & \textit{0.800} & \textit{0.485} \\
Model & \scorepair{{\scriptsize AUROC}}{{\scriptsize AP}} & \scorepair{{\scriptsize AUROC}}{{\scriptsize AP}} & \scorepair{{\scriptsize AUROC}}{{\scriptsize AP}} & \scorepair{{\scriptsize AUROC}}{{\scriptsize AP}} \\
\midrule
\multicolumn{5}{@{}l}{\textit{Fixed features}}\\
Ridge regression & \scorepair{0.839}{0.947} & \scorepair{0.659}{0.727} & \scorepair{0.407}{0.812} & \scorepair{0.646}{0.591} \\
Extra Trees & \scorepair{0.605}{0.821} & \scorepair{0.625}{0.704} & \scorepair{0.645}{0.888} & \scorepair{0.556}{0.532} \\
XGBoost & \scorepair{0.694}{0.863} & \scorepair{0.627}{0.707} & \scorepair{\textbf{0.728}}{\textbf{0.903}} & \scorepair{0.550}{0.559} \\
\addlinespace[2.6pt]
\multicolumn{5}{@{}l}{\textit{From scratch: native 3D}}\\
Light residual & \scorepair{0.577}{0.741} & \scorepair{0.652}{0.713} & \scorepair{0.583}{0.853} & \scorepair{0.686}{0.657} \\
VGG-style & \scorepair{0.425}{0.651} & \scorepair{0.729}{0.792} & \scorepair{0.664}{0.886} & \scorepair{0.750}{0.751} \\
ResNet-18 & \scorepair{0.446}{0.725} & \scorepair{0.657}{0.713} & \scorepair{0.552}{0.856} & \scorepair{0.702}{0.682} \\
MedNeXt & \scorepair{0.744}{0.895} & \scorepair{0.650}{0.725} & \scorepair{0.611}{0.881} & \scorepair{0.686}{0.676} \\
Video Swin & \scorepair{0.599}{0.779} & \scorepair{0.668}{0.730} & \scorepair{0.648}{0.883} & \scorepair{0.728}{0.709} \\
\addlinespace[2.6pt]
\multicolumn{5}{@{}l}{\textit{From scratch: slice-wise 2D}}\\
Light residual & \scorepair{0.498}{0.708} & \scorepair{0.655}{0.717} & \scorepair{0.522}{0.789} & \scorepair{0.675}{0.654} \\
VGG-style & \scorepair{0.696}{0.877} & \scorepair{0.763}{\textbf{0.812}} & \scorepair{0.568}{0.868} & \scorepair{0.765}{0.779} \\
ResNet-18 & \scorepair{0.649}{0.833} & \scorepair{0.716}{0.771} & \scorepair{0.586}{0.795} & \scorepair{0.768}{0.781} \\
ConvNeXt V2 Atto & \scorepair{0.609}{0.823} & \scorepair{0.675}{0.733} & \scorepair{0.509}{0.806} & \scorepair{0.721}{0.686} \\
Swin V2-Tiny & \scorepair{0.484}{0.719} & \scorepair{0.636}{0.714} & \scorepair{0.472}{0.790} & \scorepair{0.658}{0.660} \\
\addlinespace[2.6pt]
\multicolumn{5}{@{}l}{\textit{MedRule: strategy and feedback limit}}\\
Open-ended, 5 & \scorepair{\textbf{0.881}}{\textbf{0.961}} & \scorepair{\textbf{0.771}}{0.809} & \scorepair{0.386}{0.730} & \scorepair{0.783}{0.792} \\
Open-ended, 12 & \scorepair{0.776}{0.909} & \scorepair{0.734}{0.792} & \scorepair{0.534}{0.846} & \scorepair{0.764}{0.752} \\
Open-ended, 50 & \scorepair{0.782}{0.927} & \scorepair{0.770}{0.793} & \scorepair{0.590}{0.878} & \scorepair{0.781}{0.774} \\
Hypothesis-driven, 5 & \scorepair{0.716}{0.874} & \scorepair{0.744}{0.791} & \scorepair{0.608}{0.853} & \scorepair{\textbf{0.792}}{\textbf{0.797}} \\
Hypothesis-driven, 12 & \scorepair{0.869}{0.953} & \scorepair{0.728}{0.789} & \scorepair{0.565}{0.847} & \scorepair{0.749}{0.715} \\
Hypothesis-driven, 50 & \scorepair{0.827}{0.923} & \scorepair{0.703}{0.777} & \scorepair{0.293}{0.726} & \scorepair{0.760}{0.779} \\
\midrule
\multicolumn{5}{@{}l}{\textit{ImageNet-1K reference: slice-wise 2D}}\\
ResNet-18 & \scorepair{0.597}{0.792} & \scorepair{0.769}{0.812} & \scorepair{0.772}{0.920} & \scorepair{0.730}{0.788} \\
ConvNeXt-Tiny & \scorepair{0.663}{0.828} & \scorepair{0.809}{0.827} & \scorepair{0.481}{0.820} & \scorepair{0.747}{0.766} \\
Swin V2-Tiny & \scorepair{0.667}{0.862} & \scorepair{0.818}{0.822} & \scorepair{0.590}{0.845} & \scorepair{0.781}{0.791} \\
\bottomrule
\end{tabular*}
\par\smallskip\raggedright\footnotesize
Pneumonia, Breast and Retina are MedMNIST tasks. AP reference is test prevalence (mean class prevalence for Retina). Table~\ref{tab:references} identifies the models selected by source development AUROC.
\end{table}

\begin{table}[!htbp]
\caption{Reference models selected by source development AUROC. Each row identifies the comparators used for both test metrics. For external evaluation the source choices carried over unchanged.}
\label{tab:references}
\centering
\footnotesize\setlength{\tabcolsep}{3pt}\renewcommand{\arraystretch}{1.13}
\begin{tabular*}{\linewidth}{@{\extracolsep{\fill}}lllll@{}}
\toprule
Source & External cohort & Fixed features & From scratch & ImageNet-1K\\
\midrule
Shenzhen & Montgomery & Extra Trees & VGG-style & ConvNeXt-Tiny\\
PneumoniaMNIST & --- & XGBoost & VGG-style & ConvNeXt-Tiny\\
BreastMNIST & --- & Extra Trees & VGG-style & ConvNeXt-Tiny\\
RetinaMNIST & --- & Extra Trees & Swin V2-Tiny & Swin V2-Tiny\\
ACDC & Sunnybrook & Ridge & Slice VGG-style & Slice Swin V2-Tiny\\
ISIC 2020 & --- & XGBoost & VGG-style & ConvNeXt-Tiny\\
STOIC2021 & RICORD & Ridge & Slice VGG-style & Slice Swin V2-Tiny\\
\bottomrule
\end{tabular*}
\end{table}

\lead{Fixed-feature classifiers.} Each of the three classifiers achieved the highest test AUROC in its family on at least one task. On BreastMNIST, Extra Trees reached 0.883, ahead of XGBoost (0.844) and ridge regression (0.768). On PneumoniaMNIST, XGBoost led on both AUROC (0.952) and AP (0.968). On ACDC cardiac MRI, ridge regression reached 0.839 AUROC, ahead of XGBoost (0.694) and Extra Trees (0.605).

\lead{Neural networks trained from scratch.} On Shenzhen, the 12-round hypothesis-driven program reached 0.900 AUROC. Swin V2-Tiny led the networks with 0.895, followed by ConvNeXt V2 Atto at 0.888, while the development-selected VGG-style network reached 0.879. On RetinaMNIST, the three open-ended programs achieved macro AUROCs of 0.795--0.802 and macro APs of 0.456--0.491. The highest corresponding network scores were 0.752 and 0.399, both from VGG-style.

On PneumoniaMNIST the highest MedRule AUROC was 0.969, close to the VGG-style network's 0.971. On BreastMNIST the five-round open-ended program ranked slightly below VGG-style by AUROC (0.921 versus 0.925) but above it by AP (0.857 versus 0.839). On ACDC, two MedRule programs exceeded even the strong ridge baseline: five-round open-ended exploration reached 0.881 AUROC and 12-round hypothesis-driven exploration reached 0.869. MedNeXt led the networks trained from scratch at 0.744, compared with 0.696 for the slice-wise VGG-style reference.

Supplementary Figs.~S1, S2 and S7 show the full score distributions. Tables~S4--S13 pair each program's test scores with the source development results.

\subsection{Transfer to external cohorts}
\begin{figure}[!htbp]
\centering\includegraphics[width=\linewidth]{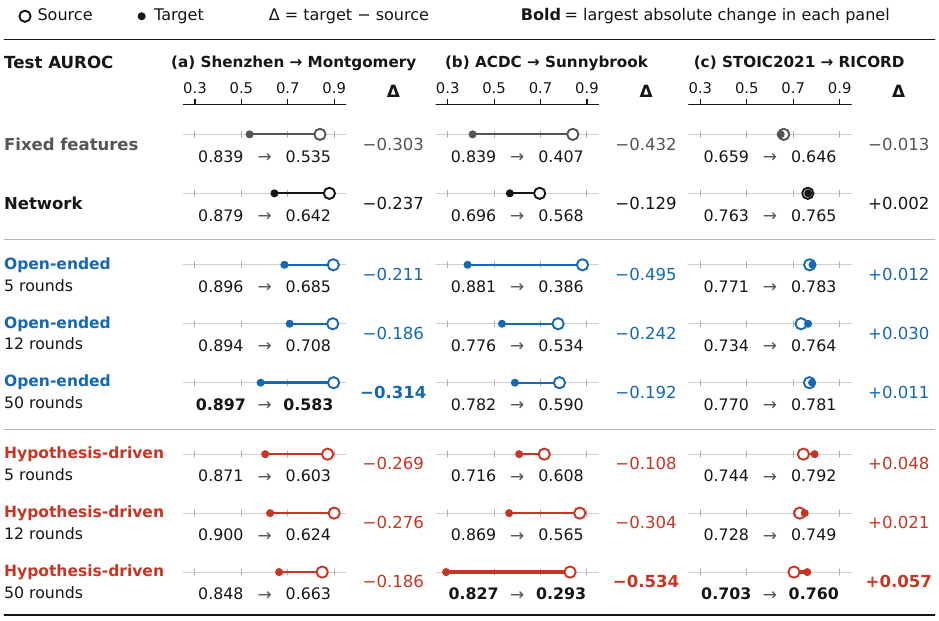}
\caption{Change in test AUROC after transfer. Each row connects the same program at source (open circle) and target (filled circle). Differences use unrounded scores. Bold marks the largest absolute change in each panel. The fixed-feature and network references are identified in Table~\ref{tab:references}. Supplementary Fig.~S8 also shows AP.}
\label{fig:transfer}
\end{figure}

Chest CT provided the clearest example of transfer without refitting. The five-round open-ended program achieved AUROCs of 0.771 on STOIC2021 and 0.783 on RICORD, compared with 0.763 and 0.765 for the slice-wise VGG-style reference (Fig.~\ref{fig:transfer}). Its RICORD AP was 0.792. The five-round hypothesis-driven program achieved the highest MedRule AUROC and AP on RICORD (0.792 and 0.797), although its AUROC on STOIC2021 was lower than the network's.

For chest radiography, the 12-round open-ended program retained an advantage over the network reference on both cohorts. AUROC declined from 0.894 on Shenzhen to 0.708 on Montgomery for MedRule and from 0.879 to 0.642 for the network.

Transfer was weakest for cardiac MRI. For example, the five-round open-ended program's AUROC fell from 0.881 on ACDC to 0.386 on Sunnybrook. Its AP was 0.730, against a positive fraction of 0.800 (36 of 45 patients). Across the six MedRule searches, Sunnybrook AUROC ranged from 0.293 to 0.608. The source-selected fixed-feature reference, ridge regression, reached 0.407, whereas XGBoost achieved the highest AUROC among models without external image weights (0.728).

\subsection{ImageNet pretraining as a reference}
\begin{figure}[!htbp]
\centering\includegraphics[width=\linewidth]{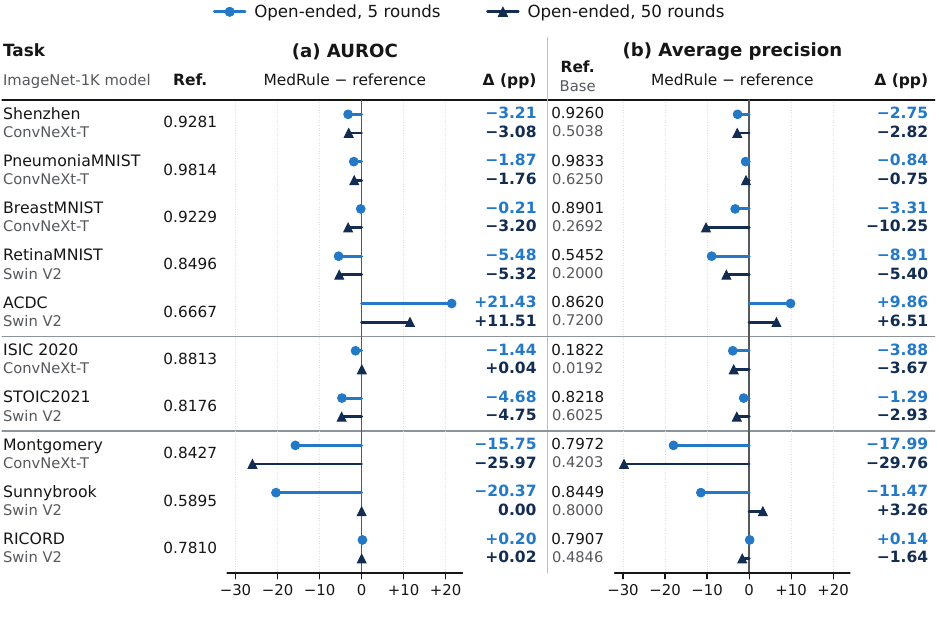}
\caption{Test differences from fine-tuned ImageNet-1K networks. Circles and triangles show the 5- and 50-round open-ended programs. Ref. gives the test score of the pretrained network chosen by source development AUROC. Under each AP reference, Base gives test prevalence (mean class prevalence for RetinaMNIST). Positive differences favor MedRule. Bold values are differences in percentage points.}
\label{fig:pretrained}
\end{figure}

The comparison with fine-tuned networks differed between the two new holdouts (Fig.~\ref{fig:pretrained}). On ISIC 2020 the 50-round open-ended program and the ConvNeXt-Tiny reference achieved nearly identical AUROCs (0.8817 and 0.8813). ConvNeXt-Tiny had higher AP (0.1822 versus 0.1455), while Swin V2-Tiny had the highest AP among the fine-tuned networks (0.2268). On STOIC2021 the fine-tuned slice-wise Swin V2-Tiny reference reached 0.8176 AUROC, exceeding the five-round open-ended program by 0.0467.

On Montgomery the ConvNeXt-Tiny reference reached 0.8427 AUROC, compared with 0.7082 for the 12-round open-ended program (Supplementary Table~S14). Cardiac MRI illustrates the distinction between selection and transfer: the slice-wise Swin V2-Tiny selected on ACDC achieved 0.667 AUROC internally and 0.590 on Sunnybrook. The highest observed AUROC among the fine-tuned models on Sunnybrook came from a different encoder, slice-wise ResNet-18 (0.772; Table~\ref{tab:models} and Supplementary Fig.~S3).

\subsection{Measurements and classifiers retained by the agents}
Both design strategies produced programs that combined multiple spatial scales, compared regions within an image or used one measurement to guide the next. Their classifiers ranged from regularized discriminants to randomized trees (Table~\ref{tab:programs}). The 50-round open-ended search used tree-free statistical classifiers on all seven tasks. Supplementary Sections~S4 and S5 give pseudocode and describe all 42 programs by modality.

\begin{table}[!htbp]
\caption{Representative measurements and classifiers from the six searches. Each row summarizes seven task-specific programs. The number denotes the limit on development reports.}
\label{tab:programs}
\footnotesize\setlength{\tabcolsep}{3.8pt}\renewcommand{\arraystretch}{1.18}
\begin{tabularx}{\linewidth}{@{}l r >{\raggedright\arraybackslash}X >{\raggedright\arraybackslash}p{.30\linewidth}@{}}
\toprule
Strategy & Limit & Examples of measurements & Statistical readouts\\
\midrule
Open-ended & 5 & Bilateral texture, radial contrast, brightness-matched color and spatial correlations & Randomized trees, ridge regression and class references\\
& 12 & Multiscale morphology, curvature, depth profiles and motion about paired centers & Trees, prototype similarities and regularized projections\\
& 50 & Directional structure, color co-occurrence, temporal synchrony and radial motion & Regularized discrimination and robust class comparisons\\
\addlinespace[4pt]
Hypothesis-driven & 5 & Directional agreement, symmetry, periodic coherence and local background contrasts & Linear discrimination, randomized trees and normal references\\
& 12 & Signed color contrasts, directional texture, harmonic motion and conditional covariance & Regularized discriminant models\\
& 50 & Residual appearance, angular variation, multiscale motion and density log ratios & Randomized trees or a multiclass discriminant\\
\bottomrule
\end{tabularx}
\end{table}

\subsection{Program revisions and feedback limits}
The six retained searches used 130 rounds of feedback. Their 910 task reports covered 228 distinct program versions, including changes to the classifier. A search could carry a program forward on one task while continuing to revise another. In the 50-round open-ended search, the retained Shenzhen program first received feedback at round 4 and the retained chest CT program at round 41 (Supplementary Table~S2 and Figs.~S5--S6).

\begin{figure}[!htbp]
\centering\includegraphics[width=\linewidth]{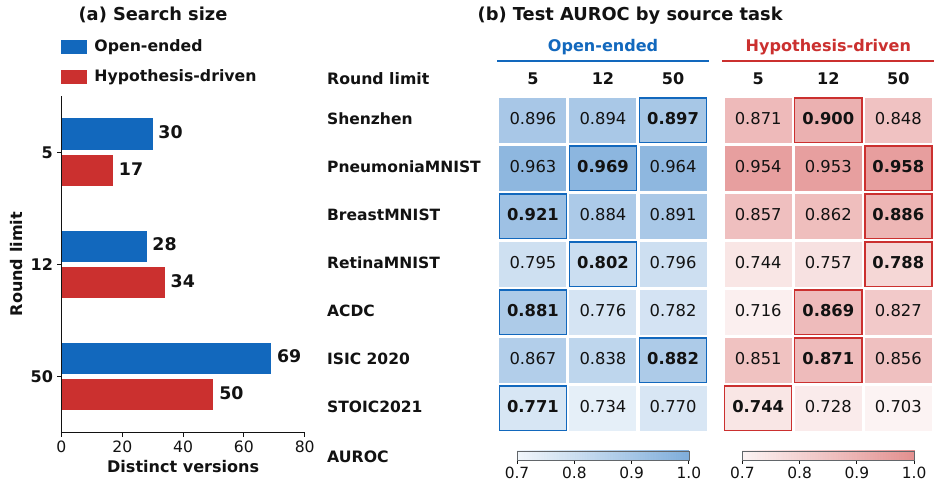}
\caption{Search size and test performance. (a) Distinct program versions evaluated on the development sets across seven tasks. (b) Test AUROC by source cohort. The outlined bold entry is the highest within each strategy and task. Each limit denotes an independent search. The longest hypothesis-driven search used 46 reports.}
\label{fig:rounds}
\end{figure}

The feedback limit associated with the highest test AUROC varied across tasks (Fig.~\ref{fig:rounds}). In the independent open-ended searches with limits of 5, 12 and 50 rounds, test AUROCs were 0.867, 0.838 and 0.882 on ISIC 2020, compared with 0.881, 0.776 and 0.782 on ACDC. Among hypothesis-driven searches, the 12-round program ranked highest on ACDC and the five-round program ranked highest on STOIC2021.

\FloatBarrier

\section{Discussion}
\subsection{When does redesigning the measurement matter?}
The new holdouts show that classical programs can approach the discrimination of modern neural networks when agents design the image measurements as well as the classifier. The comparison with fixed features helps identify where this flexibility may be most useful. On cardiac MRI, conventional measurements already supported strong internal discrimination with a linear readout. On chest CT, all six searches improved on that starting point. This contrast suggests a practical question for feature design: what information does the existing measurement leave out?

The answer also depends on the prediction objective. AUROC gives credit for ordering positive and negative cases correctly across the full sample. AP gives more weight to the precision achieved as positive cases are retrieved. In dermoscopy, where fewer than two images in a hundred were positive, the program with the best overall ranking among models trained without external image weights differed from the one with the best AP. That distinction matters when prioritizing images for review.

\subsection{Designing the comparison within an image}
Consider two dermoscopic regions that differ in color. How much of the difference remains when the pixels being compared have similar brightness? One program gave more weight to brightness-matched pixel pairs, then contrasted local color variation with variation across the full image.

A related question arises in chest CT. Two volumes can contain similar amounts of intermediate-density material but differ in how it clusters. The five-round open-ended program measured how spatial correlations changed as the neighborhood widened, using the same voxel pairs for intermediate- and high-density responses. The hypothesis-driven program at the same limit instead measured departures from the local background, distinguishing positions where opposing neighbors agreed from those where they differed. These two choices of spatial reference produced the two highest MedRule AUROCs on RICORD.

Agents could also design the order of measurement. In one cine MRI program, periodic motion and boundary contrast guided the choice of a center and radius. The program then tracked motion along rays from that center. An initial observation thus determined where the program would look next, even with a tree-free classifier.

These designs adapt established ideas in spatial statistics, path-based morphology, relative color and periodic image analysis \citep{ctVariogram,pathOpening,relativeColor,cineLocation,periodicFlow}, as well as compositional analysis and transformation-invariant recognition \citep{compositional,tangentDistance}. The design decision is where each tool belongs in a prediction procedure. In Weng's example, Fisher vectors encoded differences from a reference distribution of local descriptors \citep{wengCode,fisherVector}. Several MedRule programs instead used linear discriminant analysis at the classification stage \citep{fisherLDA}. The code makes the role of each operation explicit.

\subsection{What a feedback round measures}
A short search can yield a useful predictor because agents can inspect training images, examine out-of-fold errors and try several representations before requesting a development score. Conversely, a long search may devote its later rounds to only a subset of tasks. A round therefore measures access to feedback, while the version history shows when the agent changed a particular program.

The open-ended CT search with a 50-round limit illustrates how agents used that flexibility. The retained version combined local composition, co-occurrence and directional persistence. A later version achieved higher development AUROC, whereas the retained version had higher out-of-fold training AUROC (Supplementary Table~S3). Retaining the earlier version illustrates how the design process could draw on both sources of evidence.

\subsection{Transfer and limitations}
The five-round open-ended program for chest CT retained discrimination on RICORD, whereas the corresponding cardiac program ranked cases poorly on Sunnybrook. The cardiac cohorts differed in the conditions grouped as abnormal. Field of view and slice coverage can also affect motion and geometry measurements, and Sunnybrook included just nine normal patients. RICORD used collection membership as its label, whereas STOIC2021 used PCR status. Changes in acquisition, case mix and outcome definitions all matter when interpreting external performance \citep{translation}.

We compared complete programs on fixed splits of public datasets and chose the reference summaries at the reporting stage. Small differences in point estimates establish neither superiority nor equivalence. Input resolution, fitting procedures and optimization effort differed across configurations. The ImageNet models used external image weights, and the design agent drew on prior knowledge from pretraining.

Repeated feedback can adapt a search to its development sample \citep{adaptive,selectionBias}. The two discontinued runs increased total exposure to those samples. Each strategy and limit had one retained trajectory, so the three-seed average does not capture variability across design sessions or isolate the effect of additional feedback. Five cohorts had been used previously, and the test lock relied on procedures within one account rather than an independent custodian.

The programs expose their assumptions, but clinical interpretation requires additional evidence \citep{reader,claim2024}. We evaluated discrimination rather than calibration or clinical utility. Inferred locations were not independently verified against anatomical annotations. Because the agents could change both measurements and classifiers, the scores describe their joint performance.

\subsection{From generated programs to testable measurements}
The code suggests a direct way to study individual measurements. In dermoscopy, researchers could compare local color dispersion with and without brightness matching, holding the regions, classifier, training cases and selection procedure fixed. In CT, they could add spatial organization to a description of density abundance. An independent cohort could then show which gains persist across acquisition settings.

\section{Conclusion}
LLMs can design classical predictors whose AUROCs are competitive with those of modern neural networks trained from scratch on several medical imaging tasks. MedRule also makes the measurement itself a product of learning. Researchers can examine how a program chooses a reference, where it samples the image and how it turns those observations into a score.

\FloatBarrier
\phantomsection
\pdfbookmark[1]{References}{references}

\clearpage
\setcounter{section}{0}
\setcounter{table}{0}
\setcounter{figure}{0}
\setcounter{equation}{0}
\renewcommand{\thetable}{S\arabic{table}}
\renewcommand{\thefigure}{S\arabic{figure}}
\renewcommand{\thesection}{S\arabic{section}}
\renewcommand{\theequation}{S\arabic{equation}}
\renewcommand{\theHsection}{supp.\arabic{section}}
\renewcommand{\theHfigure}{supp.\arabic{figure}}
\renewcommand{\theHtable}{supp.\arabic{table}}
\renewcommand{\theHequation}{supp.\arabic{equation}}
\pdfbookmark[0]{Supplementary material}{supplement}
\begingroup\centering
{\large \paperTitle\par}
\vspace{5pt}
\authorBlock{\normalsize}{\footnotesize}
\vspace{7pt}
{\Large\bfseries Supplementary material\par}
\endgroup

\begingroup\linespread{.972}\selectfont

\section{How to read the experiments}
A search designs seven programs. One feedback report covers all seven. Testing the 42 retained programs in their source cohorts and transferring 18 of them yields 60 MedRule evaluations.

\subsection{Image inputs and outcome coding}
For single-frame tasks we used the entire supplied frame. The working fields were $128\times128$ grayscale for Shenzhen and Montgomery, $28\times28$ grayscale for PneumoniaMNIST and BreastMNIST, $64\times64$ RGB for RetinaMNIST and $128\times128$ RGB for ISIC 2020. Each working field spans the image available in the released dataset. The tuberculosis outcome is the labelled radiographic appearance rather than microbiological confirmation. In the breast task, normal and benign images formed the negative class and malignant images the positive class. Output orientation was mapped to malignancy once. The retinal task retained all five grades rather than imposing a referral threshold.

CT inputs comprised 64 planes of $96\times96$ voxels. Cardiac cine inputs comprised 16 phases, each with 12 planes of $80\times80$ pixels. These standardized grids preserve coverage, not native resolution or the number of original slices. A nominal physical neighborhood is discretized on the working grid using the available spacing. For cine transfer the source procedure was applied to each stack before within-patient combination. No target labels were used to select a stack, a slice, a program or a score direction.

For ACDC, dilated cardiomyopathy, hypertrophic cardiomyopathy, myocardial infarction and abnormal right ventricle were grouped against the normal category. Sunnybrook combined heart failure with and without infarction and hypertrophy against normal. STOIC2021 used the PCR classification task, not prediction of severe outcome. RICORD collection membership supplied a related but not interchangeable label. The external cohorts had neither a development partition nor a target-specific search.

\subsection{Instructions and decision rights}
Investigators fixed the tasks, feedback, seeds and scoring procedures. All six independent sessions were asked to seek patterns that would remain informative across changes in acquisition and positioning, paying particular attention to chance associations in small samples.

\lead{Open-ended.} Develop and execute a measurement procedure. Use training observations to change the representation, the spatial support, the mathematical operation or the readout. An initially successful construction can precede a mechanistic explanation. Reconsider whether a gain is plausible and whether the program can be simplified. Propose or implement new operations as needed.

\lead{Hypothesis-driven.} Identify an observation, articulate a plausible alternative explanation and state what a new measurement ought to do differently under the two accounts. Implement that distinction, examine the available evidence and record a reason to retain, replace or abandon it. The competing explanations guide the choice of measurement.

Specialist agents could propose alternatives, and the principal session selected the program to retain. In this nonrandomized study, investigators replaced two interrupted runs and added comparators as detailed in the Methods.

\section{Fitting and comparison details}
\subsection{Fixed measurements and three classifiers}
The fixed representation pooled fields on $7\times7$ cells for the smallest images, $8\times8$ for other planar images and $5\times8\times8$ for volumes. It used overlap-weighted pooling at fractional cell boundaries. Channels included mean and spread, absolute directional differences, gradient magnitude, absolute Laplacian response, mirror discrepancy, high-frequency residual and difference from a broader neighborhood. The volume representation also used through-plane second differences. Color fields added red--green, blue--yellow and channel range. Cine MRI used the temporal mean for spatial fields, supplemented by temporal standard deviation, average cyclic frame difference and first- and second-harmonic magnitudes. Mean, standard deviation and 10th and 90th percentiles across cells summarized each field.

Ridge regression standardized variables in training, used inverse square-root class-frequency weights normalized to mean one, and penalized non-intercept coefficients by $0.05n$ in the unnormalized normal equations for $n$ training cases. The randomized forest used 512 trees, square-root feature sampling, minimum leaf size two and balanced class weights. Gradient boosting used 300 rounds, depth four, learning rate 0.05, row and column sampling fractions 0.8 and histogram-based splits. These references vary the statistical readout without task-specific redesign of the measurements.

\subsection{Networks trained on the task data}
The conventional convolutional group comprised a lightweight residual network, a four-stage VGG-style model and an adapted ResNet-18. Spatial dimensionality and pooling were adapted to each input. The schedule used AdamW with weight decay 0.01, 5\% warm-up and an end rate of 1\% of peak. Peak rates were $10^{-3}$ for planar images, $7\times10^{-4}$ for CT and $5\times10^{-4}$ for cine MRI. Intensity perturbation was applied during training. In the volumetric branches, transformations within a case were coordinated rather than independently sampling a different anatomy on each slice.

The additional planar architectures were ConvNeXt V2 Atto and Swin V2 Tiny adapted for small images. Native volume models used compact MedNeXt and Video Swin classification adaptations. For cine MRI a shared volumetric encoder processed each phase before temporal aggregation. These additional networks used training-derived channel normalization, small affine and intensity perturbations, inverse square-root class weighting, cross-entropy with 0.03 label smoothing and exponential moving averages of parameters. For effective batch size $b$, peak learning rates were $0.0006\sqrt{b/32}$ for convolutional and $0.00035\sqrt{b/32}$ for windowed models. The AdamW schedule used 8\% warm-up, cosine decay, weight decay 0.05 and gradient norm clipping at one.

\begin{table}[!htbp]
\caption{Training schedules. Entries are epochs / effective batch size. The last column is full fine-tuning of ImageNet weights. Volume rows in the last block describe runs using all slices with planar encoders.}
\footnotesize
\begin{tabular*}{\linewidth}{@{\extracolsep{\fill}}lrrr@{}}
\toprule
Source & Conventional & Additional architectures & ImageNet\\
\midrule
Shenzhen & 24 / 32 & 64 / 32 & 15 / 64\\
PneumoniaMNIST & 36 / 64 & 32 / 64 & 8 / 64\\
BreastMNIST & 36 / 64 & 60 / 32 & 15 / 64\\
RetinaMNIST & 32 / 48 & 56 / 32 & 12 / 64\\
ISIC 2020 & 24 / 32 & 22 / 96 & 5 / 64\\
ACDC, volumetric & 32 / 2 & 60 / 8 & ---\\
STOIC2021, volumetric & 20 / 4 & 24 / 8 & ---\\
\midrule
ACDC, slice-wise & 36 / 4 & 36 / 4 & 18 / 4\\
STOIC2021, slice-wise & 12 / 8 & 12 / 8 & 6 / 8\\
\bottomrule
\end{tabular*}
\end{table}

\subsection{Slice-wise processing and pretraining}
The slice-wise alternatives resized each slice to $128\times128$ by bilinear interpolation and used one shared encoder across the case. A 128-dimensional projection restored an ordered sequence. A depthwise convolution of width three, pointwise mixing, residual connections and normalized weights combined the slices. Cardiac studies applied this step within phase and then aggregated the 16 phases using circular temporal boundaries. The loss operated on one predicted class distribution per case. The five randomly initialized encoders and the three pretrained encoders used this same aggregation design.

Slice-based AdamW training used 8\% warm-up, cosine decay, weight decay 0.03 and gradient clipping at one. Peak rates for conventional and additional randomly initialized encoders were 0.0005 and 0.00035. Fine-tuning used 0.00003 for the encoder and 0.0006 for aggregation and classification. Weighting and label smoothing followed the additional network protocol. Parameters were taken at the scheduled end using an exponential moving average, not at a development maximum. Figure~S4 compares the two ways of processing volumes. Their architecture sets and schedules differ.

For planar transfer learning, official ImageNet-1K parameters initialized ResNet-18, ConvNeXt-Tiny and Swin V2-Tiny. The last classifier was replaced and all layers were trained. Images were resized to $128\times128$ without cropping; grayscale channels were replicated before ImageNet normalization. This common resolution differs from the standard pretrained evaluation resolutions. Ordinary cross-entropy and AdamW used peak rates of 0.00005 for the backbone and 0.001 for the head, 10\% warm-up, cosine decay and terminal moving-average weights. The ConvNeXt V2 Atto and pretrained ConvNeXt-Tiny configurations differ in both architecture and initialization.

\subsection{Aggregation, reporting and interpretation}
The three seed settings were 20261228, 20261229 and 20261230. For each case $i$ we formed $\bar p_i=\tfrac13\sum_{s=1}^3p_{is}$ before calculating either metric. Deterministic procedures can produce identical outputs across seeds. Let $n_+$ and $n_-$ count positive and negative units and let $r_i$ denote the positive score. With $P_k$ and $R_k$ denoting precision and recall at successively lower distinct thresholds, the summaries are
\[
 \mathrm{AUROC}=\frac{1}{n_+n_-}
 \sum_{i:y_i=1}\sum_{j:y_j=0}
 \left[\mathbf 1(r_i>r_j)+\tfrac12\mathbf 1(r_i=r_j)\right],
 \quad
 \mathrm{AP}=\sum_{k}(R_k-R_{k-1})P_k,\quad R_0=0 .
\]
AP here is not the trapezoidal area of an interpolated precision--recall curve. For the retinal task each grade supplied its own positive class; all grades received equal weight regardless of frequency. For a binary task, the prevalence reference is $\pi=n_+/(n_++n_-)$. It is the precision of a rule that calls all units positive. For the five-class macro average, $\frac{1}{5}\sum_{k=1}^5\pi_k=0.200$. The reference is descriptive, not an exact finite-sample expectation for a random permutation. AP changes with class composition. Consequently, direct comparisons should use the same test units and outcome.

There were six planar evaluation cohorts with 17 configurations each and four volumetric cohorts with 22 each. Of the 190 resulting sets, 60 were from MedRule, 30 from fixed measurements, 70 from networks trained from scratch and 30 from pretrained networks. We reused previously sealed predictions where available. The tables report all six searches with the original score directions and source fits, using threshold-free ranking metrics.

\FloatBarrier
\begingroup\setlength{\textfloatsep}{10pt}\setlength{\intextsep}{9pt}

\section{Tracing a program through development}
Table~S2 identifies the round in which each retained version first received development feedback. Version counts include classifier changes and cover only procedures submitted for feedback. Figure~S5 shows the full histories.

\begin{table}[!htbp]
\caption{Versions and feedback. Limits of 5, 12 and 50 were set independently for each strategy. The final hypothesis-driven search used 46 reports. Counts are within task and session.}
\small\setlength{\tabcolsep}{4pt}
\begin{tabular*}{\linewidth}{@{\extracolsep{\fill}}lrrrrrr@{}}
\toprule
 & \multicolumn{3}{c}{Open-ended} & \multicolumn{3}{c}{Hypothesis-driven}\\
\cmidrule(lr){2-4}\cmidrule(l){5-7}
Source & 5 & 12 & 50 & 5 & 12 & 50\\
\midrule\multicolumn{7}{@{}l}{\textit{Number of distinct recorded versions}}\\
Shenzhen & 5 & 4 & 11 & 2 & 5 & 8 \\
PneumoniaMNIST & 2 & 3 & 7 & 1 & 5 & 4 \\
BreastMNIST & 4 & 4 & 10 & 3 & 4 & 7 \\
RetinaMNIST & 5 & 4 & 11 & 3 & 5 & 7 \\
ACDC & 4 & 5 & 9 & 3 & 5 & 7 \\
ISIC 2020 & 5 & 4 & 10 & 2 & 5 & 7 \\
STOIC2021 & 5 & 4 & 11 & 3 & 5 & 10 \\
\midrule\multicolumn{7}{@{}l}{\textit{First feedback round of the program ultimately retained}}\\
Shenzhen & 3 & 10 & 4 & 3 & 4 & 41 \\
PneumoniaMNIST & 3 & 7 & 43 & 1 & 4 & 45 \\
BreastMNIST & 3 & 7 & 33 & 2 & 10 & 33 \\
RetinaMNIST & 3 & 2 & 42 & 5 & 9 & 28 \\
ACDC & 4 & 12 & 20 & 2 & 11 & 36 \\
ISIC 2020 & 5 & 11 & 38 & 3 & 10 & 17 \\
STOIC2021 & 5 & 12 & 41 & 4 & 11 & 46 \\
\bottomrule
\end{tabular*}
\end{table}

\subsection{Chest CT: a return to an earlier idea}
The longer open-ended search initially combined local composition with neighborhood co-occurrence. At round 25 it explored directional structure without retaining the entire co-occurrence representation. The development AUROC improved relative to round seven, but the out-of-fold training score moved in the other direction. A simpler composition-based version then provided a reference for reconsidering the other measurements. By round 41 the agent had brought composition, co-occurrence and cross-scale directional information together. The search subsequently tested a different spatial reference and returned to the round-41 program.

\begin{table}[!htbp]
\caption{Selected decisions in the 50-round open-ended STOIC2021 search. Out-of-fold training AUROC and development AUROC informed the choice of program. The round-41 program was retained for testing.}
\footnotesize
\begin{tabular*}{\linewidth}{@{\extracolsep{\fill}}r l rr@{}}
\toprule
Round & Representation & Out of fold & Development\\
\midrule
7 & Block composition with co-occurrence & 0.7498 & 0.7480\\
25 & Composition and directional tensors & 0.7407 & 0.7614\\
26 & Composition, contact and transitions & 0.7293 & 0.7579\\
41 & Composition, co-occurrence and directional persistence & 0.7610 & 0.7452\\
48 & Revised reference around a low-density centroid & 0.7484 & 0.7677\\
\bottomrule
\end{tabular*}
\end{table}

Rounds 41 and 48 illustrate the trade-off: the earlier version ranked training cases better out of fold, while the later version ranked development cases better. The retained version combined composition, spatial co-occurrence and directional persistence.
\par\endgroup
\FloatBarrier
\clearpage
\endgroup

\section{Pseudocode for the retained measurements}
\label{sec:pseudocode}
Algorithm~1 separates program design from scoring. Algorithms~2--7 each illustrate a measurement module from a different search. Section~\ref{sec:atlas} describes how these modules enter the complete programs for each modality.

\newenvironment{steps}[1]{\par\medskip\noindent\begin{minipage}{\linewidth}
\hrule\smallskip\small\noindent\textbf{#1}\par\smallskip\hrule\smallskip
\begin{enumerate}[leftmargin=1.9em,label=\arabic*.,itemsep=1.5pt,parsep=0pt,topsep=1.5pt]}{\end{enumerate}\smallskip\hrule\end{minipage}\par}

\begin{steps}{Algorithm 1. Design, retention and inference}
\item \textbf{Given:} Seven source training sets, a feedback strategy and an upper limit $L$.
\item \textbf{For each} design session independently, initialize the task records.
\item \quad \textbf{Repeat} while there is a substantive revision to consider and fewer than $L$ reports:
\item \qquad Propose, revise or restore a program for one or more source tasks.
\item \qquad Fit on training data; inspect training cases and out-of-fold evidence.
\item \qquad Commit one version per task, retaining previous versions where appropriate.
\item \qquad Receive only aggregate development AUROC and AP; record the choices.
\item \quad Retain a scoring procedure and training-derived state for every task.
\item Apply each retained procedure to the corresponding test images without redesign.
\item Lock all predictions, including comparator predictions, before linking outcomes.
\end{steps}

\begin{steps}{Algorithm 2. Open-ended, 5: correlation decay in chest CT}
\item \textbf{Given:} A CT volume with working voxel spacing.
\item Estimate two reference intensities and map each voxel to a relative density $u_i$.
\item Compute support weights $w_i$ and intermediate- and high-density responses $M_i,H_i$.
\item \textbf{For} nominal box widths $r$ of 12 and 45\,mm:
\item \quad For each center $i$, include neighbors $j$ in the box except $i$ itself.
\item \quad Use weight $w_iw_j$ on exactly the same pairs for the two response fields.
\item \quad Compute the weighted pair correlations $\rho_r(M)$ and $\rho_r(H)$.
\item \textbf{Return} both drops from 12 to 45\,mm and their difference, alongside the other features.
\end{steps}

\begin{steps}{Algorithm 3. Open-ended, 12: retinal response shape}
\item \textbf{Given:} A color fundus photograph.
\item Form log-green and chromatic contrast fields.
\item \textbf{For each} field and scale, estimate the local Hessian $H$.
\item \quad Weight same-sign curvatures by $4\max(\det H,0)/[(\operatorname{tr} H)^2+\epsilon]$.
\item \quad Summarize the upper tail of the response and its spatial clustering.
\item \textbf{Return} the scale-specific summaries. Large responses correspond to comparable, same-sign curvatures.
\end{steps}
\clearpage

\begin{steps}{Algorithm 4. Open-ended, 50: conditional sampling of cine MRI}
\item \textbf{Given:} A cine series with 16 phases and the associated spatial sampling.
\item Compute the complex first temporal harmonic at each position.
\item \textbf{For each} candidate center and each of six radii:
\item \quad Sample the harmonic around the circle at 12 angles.
\item \quad Compute coherent motion, the inner--outer contrast and the fraction covered.
\item \quad Combine them into the vote defined in the cine MRI section of the atlas.
\item Select a radius and use support from nearby positions and slices to place a center.
\item At each phase, track radial profiles along 16 rays relative to the selected center.
\item \textbf{Return} summaries of expansion, offset and distortion with the other motion variables.
\end{steps}

\begin{steps}{Algorithm 5. Hypothesis-driven, 5: opposing references in chest CT}
\item \textbf{Given:} A volume expressed in relative intensities.
\item \textbf{For each} axis and each nominal offset of 5 or 12\,mm:
\item \quad For central value $c$, read opposing samples $p,q$ and define $b=(p+q)/2$.
\item \quad Set $\Delta=c-b$ and $w=1/[1+\{32(p-q)\}^2]$.
\item \quad Assign the comparison to one of 32 background bins using $b$.
\item \quad Accumulate signed and absolute departures under both $w$ and $1-w$.
\item \textbf{Return} summaries for agreeing and disagreeing neighbors with intensity statistics.
\end{steps}

\begin{steps}{Algorithm 6. Hypothesis-driven, 12: spatial evidence for periodic motion}
\item \textbf{Given:} A cine series and scales of 5 and 10\,mm.
\item Estimate first and second temporal harmonics $F_1,F_2$ after nuisance adjustment.
\item Compute the mean image gradient and Hessian; form $Q=F_1^2$.
\item Construct second-harmonic predictions for normal and transverse curvature.
\item Remove the projection along $Q$ from both predictions and from $F_2$.
\item \textbf{Return} normalized complex agreement between each residual prediction and the observed residual. The agreement quantifies consistency with the motion model.
\end{steps}

\begin{steps}{Algorithm 7. Hypothesis-driven, 50: density composition in chest CT}
\item \textbf{Given:} A CT volume and the coverage adjustment fitted in training.
\item Compute $2\times2\times2$ block means and scale them by a within-case upper percentile.
\item Assign five soft density memberships and combine the two lowest.
\item Summarize the four proportions using three orthogonal log contrasts.
\item Apply the stored adjustment to the selected coverage-sensitive variables.
\item \textbf{Return} the measurements after applying the source-derived correction.
\end{steps}

\clearpage

\section{Atlas of the frozen measurement programs}
\label{sec:atlas}

A useful way to read an image measurement is to ask what would change its value. Two patches can have the same mean intensity and differ in how their bright pixels cluster. Two regions can have similar texture and differ in how that texture continues across a boundary. The programs below differ both in what they compare and in how they choose a reference for that comparison.

Each entry names the design strategy and the limit on rounds of development feedback. The hypothesis-driven search with a limit of 50 used 46 rounds. Table~S2 gives the first appearance of each retained program. We describe the principal operations of all 42 source-task programs. Montgomery, Sunnybrook and RICORD reused the Shenzhen, ACDC and STOIC2021 programs, respectively. Symbols are local to each section. Pixel distances refer to the working image; physical windows are discretized using voxel spacing. Equations omit small numerical stabilizers unless shown.

\subsection{Chest radiography: which differences survive an internal comparison?}

Both Shenzhen and PneumoniaMNIST admit a simple reference: compare opposite sides of the same image at a similar height. Bilateral change can weaken this contrast. Conversely, positioning and image processing can make healthy regions look dissimilar. Several programs therefore retained the regional measurements alongside their differences.

\noindent\textbf{Open-ended, 5.}
For a smoothed image $b$, direction $e$ and offset $r$, define
\[
 K_r(x)=b(x)-\tfrac12\{b(x-re)+b(x+re)\}.
\]
A narrow bright ridge can give a large response at both $r$ and $2r$, whereas a broad ridge may become more conspicuous at $2r$. Energy ratios, normalized inner products and polarity describe this change on the same smoothed image. Shenzhen compared lateral fields with central and inferior regions. PneumoniaMNIST combined scale comparisons with within-image ranks, matched heights and directional texture. A predictive reference region could itself carry acquisition information.

\noindent\textbf{Open-ended, 12.}
Shenzhen used grayscale openings and closings across increasing radii. Differences between adjacent radii describe when bright and dark structures disappear. PneumoniaMNIST instead measured texture relative to a wider neighborhood, preserving variation within a broad field.

\noindent\textbf{Open-ended, 50.}
After centering by the image median and scaling by a quantile span, the Shenzhen program measured mirrored block means, side differences, fine and coarse directional second differences and turns across opposing points (113 variables). PneumoniaMNIST retained 71 variables emphasizing broad relative density, mirror differences and order relations. It dropped some single-pixel directional terms without discarding all fine detail.

\noindent\textbf{Hypothesis-driven, 5.}
Shenzhen represented orientation by the doubled angle, so that a line and its reverse agree. It compared reflected directional residuals and their inner products across scales. PneumoniaMNIST retained overlapping horizontal bands to compare regions at similar heights without imposing sharp boundaries.

\noindent\textbf{Hypothesis-driven, 12.}
Both tasks used smoothly weighted windows for directional energy and mirror comparisons. The readout also examined residual spread after removing the direction separating the class means. Variation perpendicular to that direction can distinguish classes with similar projections onto it.

\noindent\textbf{Hypothesis-driven, 50.}
For Shenzhen, the training-fold mean image and its derivatives supplied directions approximating intensity, shift and scale changes. The program projected out these directions before measuring residual slopes and curvature in a 21-variable representation. This local approximation cannot undo large changes in pose. PneumoniaMNIST retained central versus lateral contrasts, mirror differences and fine versus coarse texture.

\subsection{Breast ultrasound: enclosure versus depth order}

A dark center may brighten on both sides, or it may lie on a transition from bright to dark tissue. Comparing opposite rays asks about enclosure. Swapping the order of two samples along the beam asks a different question about depth.

\noindent\textbf{Open-ended, 5.}
A soft centroid weighted by dark contrast set the origin of 32 rays. The program compared inner and outer rings, radial and tangential variation, angular harmonics, same-depth references and texture across scales. A second dark region can pull the centroid away from the structure of interest.

\noindent\textbf{Open-ended, 12.}
A same-depth background supplied the local reference for echoes sampled upstream and downstream at distances of 3, 6 and 9 pixels.

\noindent\textbf{Open-ended, 50.}
One module measured simultaneous brightening at opposite points on rings of radii 2, 4 and 6 pixels. Another removed lateral means and examined echoes 4 and 8 rows downstream. The two modules independently sampled the image and together contributed 68 variables. Signed inverse-hyperbolic-sine deviations and their magnitudes allowed either tail to influence classification.

\noindent\textbf{Hypothesis-driven, 5.}
The program sought bilateral brightening along four axes and compared responses above and below each location. Requiring support on opposite sides reduces the response to a single straight edge.

\noindent\textbf{Hypothesis-driven, 12.}
Let $d(y)$ denote relative darkness and $q(y)$ a deficit in vertical texture. The directed moment
\[
 A(r)=\mathbb E\{d(y)q(y+r)-q(y)d(y+r)\}
\]
averages over valid pairs. A texture deficit preferentially below a dark response gives a different sign from the reverse arrangement. Symmetric co-occurrence cannot make this distinction. The image axis need not coincide exactly with the acoustic beam.

\noindent\textbf{Hypothesis-driven, 50.}
Two scales of opposing brightening and angular harmonics of orders two and four described elongated and more complex patterns. The retained program did not require a one-way shadow behind a dark region.

\subsection{Retinal photographs: compact spots, extended paths and ordered grades}

A dark line can resemble a chain of spots. Local curvature and continuation along a path offer complementary ways to distinguish these appearances.

\noindent\textbf{Open-ended, 5.}
Alongside green-channel curvature, bright and dark spots and chromatic differences, the program asked how far a response $q$ could continue through a bend. Starting with $P_0=q$, it computed
\[
 P_{k+1}(x)=\min\{q(x),\,\max_{z\in\mathcal N_+(x)}P_k(z)\},
\]
where $\mathcal N_+$ contains three forward neighbors. The stronger continuation wins, but its weakest point limits the path. The program compared two and five steps in each direction and measured enrichment in residual color differences.

\noindent\textbf{Open-ended, 12.}
For a Hessian $H$ of log-green or chromatic contrast at a given scale, $4\max(\det H,0)/[(\operatorname{tr}H)^2+\epsilon]$ approaches one for comparable, same-sign curvatures and zero for a line or saddle. Tail and clustering statistics summarized the response. This program came from the second round, before later experiments with ordering constraints.

\noindent\textbf{Open-ended, 50.}
Positive and negative green residuals, color and directional anisotropy contributed 117 variables. The readout borrowed information across grades. With transformed class means in the rows of $M$, counts in diagonal $N$, and second-difference matrix $D_2$, it solved
\[
 (N+\lambda D_2^\top D_2)\widetilde M=NM,\qquad
 \lambda=\tfrac16\min_k N_{kk}.
\]
The penalty discourages abrupt changes of slope across the five centers without imposing monotonicity on any variable. A shared covariance estimated around the smoothed centers, with $0.25I$ added, supplied the discriminant. A true abrupt transition could be attenuated.

\noindent\textbf{Hypothesis-driven, 5.}
The program compared directional responses in neighboring cells, across scales and across color channels, asking whether local orientation persisted under a change of representation.

\noindent\textbf{Hypothesis-driven, 12.}
The program measured where bright and dark responses coincided across color axes, preserving polarity rather than reducing both to unsigned contrast.

\noindent\textbf{Hypothesis-driven, 50.}
Relative color, absolute color and closure across opposite sides of a candidate center entered a regularized five-class discriminant. This retained absolute color as a potential cue, including any dependence on the camera.

\subsection{Dermoscopy: does color vary at comparable brightness?}

Redness may change with both tissue appearance and illumination. A reference can be defined using other pixels of similar brightness in the same image. Restricting the comparison further to nearby pixels distinguishes local variation from differences across the field.

\noindent\textbf{Open-ended, 5.}
On a $64\times64$ grid, let $r,g,b$ denote log channels, each stabilized before taking logs by adding $0.14$ times its channel mean plus $10^{-5}$. Define $L=(r+2g+b)/4$ and $c=(r-g,g-b)^\top$. One calculation examined residual covariance after fitting $c$ to a quadratic in $L$. A separate calculation assigned brightness ranks to nine overlapping triangular basis functions, giving a vector $h_i$ for pixel $i$. With spatial weights $w_i$ and cell index $s_i$, set
\[
 Q_{ij}=w_iw_j h_i^\top h_j\,\mathbf 1\{s_i=s_j,\ i\ne j\},\qquad
 \Gamma=\frac{\sum_{ij}Q_{ij}(c_i-c_j)(c_i-c_j)^\top}{2\sum_{ij}Q_{ij}}.
\]
Pairs with similar brightness receive greater weight. The program compared dispersion and the smaller eigenvalue of $\Gamma$ in grids of width 8 or 20 pixels, each with two offsets, against their whole-field counterparts. A second color direction can thus contribute even when one dominant gradient accounts for most variation.

A related statistic used regularized squared Mahalanobis distance $d^2$ from a brightness-matched color distribution. The bounded weight $[d^2/(4+d^2)]^2$ emphasized rare colors, whose clustering was measured over 3- and 9-pixel neighborhoods. The explicit self-exclusion in $Q$ did not extend to every estimate of the reference distribution.

\noindent\textbf{Open-ended, 12.}
The program traced 48 radial profiles from a softly weighted center and measured co-occurrence of residual colors after accounting for brightness. Both spatial arrangements can also reflect hair or illumination gradients.

\noindent\textbf{Open-ended, 50.}
A $32\times32$ representation supplied brightness-adjusted log-color distributions, signed and unsigned residual co-occurrences and angular moments of orders two to four around a darkness-weighted center. The program returned to the $128\times128$ image for grain within blocks of width 2, 4 and 8 and its association with darkness. Averaging first would have erased this within-block variation.

The readout placed ten landmarks $q_j$ at training percentiles $5,15,\ldots,95$ for each of 122 variables. With $s=\max\{0.05(q_{95}-q_5),10^{-7}\}$, it used
\[
 r(x)=\tfrac1{10}\sum_{j=5,15,\ldots,95}\operatorname{clip}((x-q_j)/s,-1,1),
 \qquad \phi(x)=\big(\sqrt3\,r(x),\,\sqrt5\,[3r(x)^2-1]/2\big).
\]
This readout used 244 coordinates to distinguish a signed shift from an excess at either extreme. The shared covariance gave equal weight to empirical and class-balanced estimates.

\noindent\textbf{Hypothesis-driven, 5.}
Half-turn asymmetry was corrected for first-order displacement. For a two-dimensional structure tensor $J$, the decomposition into $2\sqrt{\det J}$ and $\operatorname{tr}J-2\sqrt{\det J}$ separated distributed from directional variation. Color-gradient components orthogonal to the local RGB vector reduced sensitivity to a common change of gain.

\noindent\textbf{Hypothesis-driven, 12.}
After removing a linear darkness trend from negative-log chromatic contrasts, the program measured their normalized covariance with residual quadratic brightness variation and examined background modulation after removing shared low-order effects.

\noindent\textbf{Hypothesis-driven, 50.}
Angular amplitudes on a $64\times64$ grid complemented a secondary color axis. Local coexistence and spatial separation along this axis distinguish interspersed colors from two contiguous regions with the same palette.

\subsection{Cardiac cine MRI: where does periodic motion occur?}

A temporal harmonic describes repetition but not its source. The programs used the relationship between time and space in two ways: to select where to measure next and to ask whether the observed waveform agreed with a displacement model. The working sequence comprised 16 phases and 12 planes.

\noindent\textbf{Open-ended, 5.}
A local ridge fit related the temporal fundamental to image gradients. The program decomposed the resulting flow into expansion, rotation and shear, and used soft edge pairs along 24 directions to measure spacing, phase and synchrony. The retained version preceded a later experiment with competing centers.

\noindent\textbf{Open-ended, 12.}
Brightness, motion and a preference for central locations guided two softly competing axes. On 24 rays, adding opposing radii reduced the first-order effect of center drift. The program compared the weaker area response and synchrony across the two structures, without assigning them anatomical labels.

\noindent\textbf{Open-ended, 50.}
For each candidate center and six physical radii, the program sampled the complex temporal fundamental $H$ at 12 angles. Let $P=|\operatorname{mean}_{\theta}H|^2$, $D$ be the squared difference of inner and outer mean brightness, $V$ the sum of their within-ring variances, and $c$ the covered fraction. With a noise term $\eta$, the vote was
\[
 S=P\,\frac{P}{\operatorname{mean}_{\theta}|H|^2+\eta}\,
        \frac{D}{D+V+0.04}\,c^2 .
\]
Strong motion with opposing phases cancels in $P$. A weak boundary or incomplete ring further reduces the vote. The best radius at each position and support from neighboring positions and slices determined a center for each plane. The selected radius guided edge polarity and radial tracking over 16 rays at each phase. Angular modes zero, one and two summarize synchronous expansion, offset and biaxial distortion. Any periodic edge can contribute to the vote, including edges outside the heart. The modes describe image motion around the chosen center.

Eight ring variables joined 16 motion, flow and extent variables. For each class with median $m$ and shrunken scale $u$ in a coordinate, the cost was $\log u+\tfrac52\log[1+(x-m)^2/(4u^2)]$. Comparing costs for both classes avoids automatically treating every departure from the normal reference as evidence for the other class.

\noindent\textbf{Hypothesis-driven, 5.}
The program examined harmonics one through four. It projected the fundamental off a constant, the mean image and its gradients, squared complex responses to bring opposite phases into agreement, and compared spatial coherence and deviation from a normal reference.

\noindent\textbf{Hypothesis-driven, 12.}
A nonsinusoidal waveform alone can generate a second harmonic. A small displacement with fundamental $a$ makes a more specific prediction: to second order, the first response depends on $-a^\top g$ and the second on $a^\top H a/2$, where $g$ and $H$ are the mean image gradient and Hessian. After removing components explained by common intensity change and translation, the program examined complex harmonics $F_1,F_2$ at 5 and 10\,mm. Put $Q=F_1^2$, $\lambda=\operatorname{mean}\|g\|^2$ and define
\[
 c_n=g^\top H g,\quad c_t=(\|g\|^2\operatorname{tr} H-c_n)/2,\quad
 P(c)=\frac{Qc}{2(\|g\|^2+\lambda)^2},\qquad
 R(z)=z-Q\frac{\langle Q,z\rangle}{\langle Q,Q\rangle}.
\]
The complex inner product conjugates its first argument. Projection by $R$ removes coupling proportional to $Q$ alone. Normalized complex inner products of $R(F_2)$ with $R(P(c_n))$ and $R(P(c_t))$ then compare predictions along the gradient and transverse to it. Agreement indicates consistency with a spatial model; it cannot uniquely recover tissue displacement.

\noindent\textbf{Hypothesis-driven, 50.}
The program contrasted local and broader responses at 28 and 55\,mm and pooled normalized coupling across slices. In $h_2\overline{h_1}^{\,2}$ a shift of cycle origin multiplies the two factors by opposite phases. This measures waveform coupling without the curvature prediction above.

\subsection{Chest CT: separating abundance from spatial organization}

A larger amount of intermediate-density material creates more opportunities for neighboring voxels to share that appearance. The programs varied the reference population, the admissible voxel pairs and the geometric description of the neighborhood. Relative densities below are image coordinates, not calibrated Hounsfield units.

\noindent\textbf{Open-ended, 5.}
Two intensity peaks approximating aerated material and soft tissue set a case-specific coordinate $u$. Opposing accumulations of dense material and nearby low attenuation defined continuous support $w$, without a lung mask. Gaussian responses $M$ and $H$ had centers 0.435 and 0.815 and common width 0.165 in $u$. For a nested box $B_r(i)$ of nominal width $r$ in millimeters around voxel $i$, both fields used
\[
 W_{ij}=w_iw_j\mathbf 1\{j\in B_r(i),\,j\ne i\},\qquad
 \mu=\frac{\sum_{ij}W_{ij}X_i}{\sum_{ij}W_{ij}},\qquad
 \rho_r(X)=\frac{\sum_{ij}W_{ij}(X_i-\mu)(X_j-\mu)}
                 {\sum_{ij}W_{ij}(X_i-\mu)^2}.
\]
The endpoint mean is recomputed for each field and scale. With symmetric weights, expanding the square gives
\[
 1-\rho_r(X)=\frac{\sum_{ij}W_{ij}(X_i-X_j)^2}
                    {2\sum_{ij}W_{ij}(X_i-\mu)^2},\qquad
 D=[\rho_{12}(M)-\rho_{45}(M)]-[\rho_{12}(H)-\rho_{45}(H)].
\]
Positive $D$ means that similarity falls more rapidly for the intermediate response as the box widens. The program retained individual declines, a 25\,mm intermediate-field measurement, abundance, clustering and shape descriptors. Thus $D$ makes a contrast explicit rather than adding independent information to its two components. The high-density field can itself change with disease or reconstruction.

\noindent\textbf{Open-ended, 12.}
Bilateral dense support and a 60\,mm local dark reference defined a relative increase $d$. The response $4d(1-d)$ emphasizes intermediate values on the unit interval. The program measured co-occurrence at 10 and 28\,mm and position relative to accumulated low-density support.

\noindent\textbf{Open-ended, 50.}
Forty-eight variables described composition, contacts in $4^3$ and $8^3$ voxel blocks and jumps over 38\,mm. Another 31 described density co-occurrence and elevation above nearby values. Eleven more asked whether directional structure persisted across scales. In parcels of approximately 26\,mm, physical gradients $g$ contributed to a tensor at each scale:
\[
 T=\sum_i w_i\frac{g_i g_i^\top}{\|g_i\|^2+\tau^2},\qquad
 U=T/\operatorname{tr}T .
\]
The denominator limits the influence of large gradients. For ascending eigenvalues of $U$, the weights $\lambda_3-\lambda_2$, $2(\lambda_2-\lambda_1)$ and $3\lambda_1$ sum to one and describe sheet-like, tubular and dispersed organization. They are not tissue fractions. Fine and coarse tensors $F,C$ gave alignment $\tfrac32[\operatorname{tr}(FC)-1/3]$ and change $\|F-C\|_F^2/2$. Covariances with local density indicate where directional organization persists. Alignment depends on both orientation and spectral shape; other modules still use absolute directions.

\noindent\textbf{Hypothesis-driven, 5.}
For a center $c$ and opposing samples $p,q$ about 5 or 12\,mm away along each axis, let $\Delta=c-(p+q)/2$ and $w=[1+\{32(p-q)\}^2]^{-1}$. Within 32 bins of endpoint mean, the program accumulated $\Delta$ and $|\Delta|$ separately with weights $w$ and $1-w$. Thus matching endpoints define a local background and mismatched endpoints describe transitions. A 64-bin intensity spectrum and spread measurements remained in the program.

\noindent\textbf{Hypothesis-driven, 12.}
For opposing samples $L,R$ at 9 or 30\,mm, a 15\,mm Gaussian neighborhood in the perpendicular plane excluded the center and supplied soft membership in three background strata $b$. The decomposition
\[
 \operatorname{Cov}(L,R)=\mathbb E_b[\operatorname{Cov}(L,R\mid b)]
 +\operatorname{Cov}_b(\mathbb E[L\mid b],\mathbb E[R\mid b])
\]
distinguishes association within similar backgrounds from joint changes between backgrounds.

\noindent\textbf{Hypothesis-driven, 50.}
After scaling $2^3$ block means by a case-specific 90th percentile, the program formed five soft memberships and merged the two lowest into one component. Three orthogonal log contrasts described the four resulting proportions $p$, including $\tfrac12\log[p_2p_3/(p_1p_4)]$. Training-derived regression removed estimated effects of scan coverage from selected variables. Residual dependence on coverage remains possible.

\subsection{From measurements to predictions}

The measurement and the decision rule changed together. In the five-round open-ended search, extremely randomized trees complemented ridge regression on normal ranks and Gaussian similarities to at most 160 training references. The CT and cardiac programs also used class references. For dermoscopy, a branch paired each of eight majority subsets with all positive examples, corrected the combined odds and blended the result with a full-sample branch.

The twelve-round open-ended programs combined trees with prototype similarities for radiographs and ultrasound, and with regularized projections for retinal and volumetric images. Dermoscopy combined balanced forests and a hinge-loss score. The fifty-round open-ended programs used no trees. Beyond the specialized readouts described above, radiography and CT used regularized shared-covariance discrimination. This search averaged predictions from three fold models within each seed rather than deploying a single full-training fit per seed.

The five-round hypothesis-driven programs combined linear discrimination with randomized trees, adding a normal-reference comparison for cardiac MRI. The twelve-round search used regularized analytical discrimination. The longer hypothesis-driven search retained randomized trees except for the retinal discriminant. A tree split on an already measured number differs from a program that uses an observation to choose its next sampling coordinates. The cardiac ring search illustrates the latter, despite having no tree in its classifier.

\clearpage
\section{Complete development and test results}
Tables~S4--S13 report the source development scores beside the frozen test scores. For external evaluations the development columns repeat the source results. For MedRule, the number identifies the feedback limit. In volume tasks, slice denotes an encoder shared across all slices. Table~S14 compares the six searches with the ImageNet reference chosen on each source development set. AUROC, area under the receiver operating characteristic curve; AP, average precision.

\begin{table}[H]\centering\caption{\textbf{Shenzhen.} Test AP reference: 0.5038. Development and test scores.}
\footnotesize\setlength{\tabcolsep}{4pt}\renewcommand{\arraystretch}{1.045}
\begin{tabular*}{\linewidth}{@{\extracolsep{\fill}}llrrrr@{}}
\toprule
 & & \multicolumn{2}{c}{Source development} & \multicolumn{2}{c}{Test}\\
\cmidrule(lr){3-4}\cmidrule(l){5-6}
Family & Configuration & AUROC & AP & AUROC & AP\\
\midrule
MedRule & Open-ended 5 & 0.8433 & 0.8514 & 0.8960 & 0.8986 \\
 & Open-ended 12 & 0.8768 & 0.8877 & 0.8937 & 0.8930 \\
 & Open-ended 50 & 0.8223 & 0.8344 & 0.8973 & 0.8978 \\
 & Hypothesis-driven 5 & 0.8365 & 0.8416 & 0.8713 & 0.8639 \\
 & Hypothesis-driven 12 & 0.8255 & 0.8069 & 0.8998 & 0.8873 \\
 & Hypothesis-driven 50 & 0.8205 & 0.8141 & 0.8483 & 0.8593 \\
\addlinespace[2pt]
Fixed features & Ridge & 0.7742 & 0.7955 & 0.8634 & 0.8339 \\
 & Extra Trees & 0.7877 & 0.8030 & 0.8385 & 0.8483 \\
 & XGBoost & 0.7785 & 0.7936 & 0.8408 & 0.8444 \\
\addlinespace[2pt]
From scratch & Light residual & 0.8205 & 0.8376 & 0.8706 & 0.8471 \\
 & VGG-style & 0.8871 & 0.8945 & 0.8792 & 0.8802 \\
 & ResNet-18 & 0.8116 & 0.8126 & 0.8691 & 0.8529 \\
 & ConvNeXt V2 & 0.8212 & 0.8646 & 0.8881 & 0.8834 \\
 & Swin V2 & 0.8462 & 0.8358 & 0.8953 & 0.8758 \\
\addlinespace[2pt]
ImageNet & ResNet-18 & 0.8800 & 0.8643 & 0.9075 & 0.8815 \\
 & ConvNeXt-T & 0.9003 & 0.8997 & 0.9281 & 0.9260 \\
 & Swin V2 & 0.8935 & 0.8835 & 0.9039 & 0.9202 \\
\bottomrule\end{tabular*}\end{table}
\clearpage
\begin{table}[H]\centering\caption{\textbf{PneumoniaMNIST.} Test AP reference: 0.6250. Development and test scores.}
\footnotesize\setlength{\tabcolsep}{4pt}\renewcommand{\arraystretch}{1.045}
\begin{tabular*}{\linewidth}{@{\extracolsep{\fill}}llrrrr@{}}
\toprule
 & & \multicolumn{2}{c}{Source development} & \multicolumn{2}{c}{Test}\\
\cmidrule(lr){3-4}\cmidrule(l){5-6}
Family & Configuration & AUROC & AP & AUROC & AP\\
\midrule
MedRule & Open-ended 5 & 0.9933 & 0.9977 & 0.9627 & 0.9749 \\
 & Open-ended 12 & 0.9963 & 0.9987 & 0.9687 & 0.9770 \\
 & Open-ended 50 & 0.9923 & 0.9974 & 0.9638 & 0.9759 \\
 & Hypothesis-driven 5 & 0.9908 & 0.9968 & 0.9535 & 0.9685 \\
 & Hypothesis-driven 12 & 0.9855 & 0.9950 & 0.9534 & 0.9692 \\
 & Hypothesis-driven 50 & 0.9887 & 0.9962 & 0.9577 & 0.9699 \\
\addlinespace[2pt]
Fixed features & Ridge & 0.9545 & 0.9849 & 0.9382 & 0.9499 \\
 & Extra Trees & 0.9633 & 0.9873 & 0.9457 & 0.9636 \\
 & XGBoost & 0.9659 & 0.9879 & 0.9515 & 0.9679 \\
\addlinespace[2pt]
From scratch & Light residual & 0.9964 & 0.9988 & 0.9609 & 0.9722 \\
 & VGG-style & 0.9970 & 0.9991 & 0.9712 & 0.9783 \\
 & ResNet-18 & 0.9965 & 0.9989 & 0.9608 & 0.9697 \\
 & ConvNeXt V2 & 0.9959 & 0.9987 & 0.9651 & 0.9750 \\
 & Swin V2 & 0.9965 & 0.9988 & 0.9629 & 0.9727 \\
\addlinespace[2pt]
ImageNet & ResNet-18 & 0.9965 & 0.9988 & 0.9705 & 0.9746 \\
 & ConvNeXt-T & 0.9986 & 0.9995 & 0.9814 & 0.9833 \\
 & Swin V2 & 0.9982 & 0.9994 & 0.9766 & 0.9816 \\
\bottomrule\end{tabular*}\end{table}
\begin{table}[H]\centering\caption{\textbf{BreastMNIST.} Test AP reference: 0.2692. Development and test scores.}
\footnotesize\setlength{\tabcolsep}{4pt}\renewcommand{\arraystretch}{1.045}
\begin{tabular*}{\linewidth}{@{\extracolsep{\fill}}llrrrr@{}}
\toprule
 & & \multicolumn{2}{c}{Source development} & \multicolumn{2}{c}{Test}\\
\cmidrule(lr){3-4}\cmidrule(l){5-6}
Family & Configuration & AUROC & AP & AUROC & AP\\
\midrule
MedRule & Open-ended 5 & 0.9365 & 0.9094 & 0.9208 & 0.8570 \\
 & Open-ended 12 & 0.9457 & 0.9164 & 0.8841 & 0.8002 \\
 & Open-ended 50 & 0.9340 & 0.9169 & 0.8910 & 0.7876 \\
 & Hypothesis-driven 5 & 0.9165 & 0.8883 & 0.8574 & 0.7534 \\
 & Hypothesis-driven 12 & 0.9231 & 0.8624 & 0.8624 & 0.7193 \\
 & Hypothesis-driven 50 & 0.9165 & 0.8768 & 0.8864 & 0.7925 \\
\addlinespace[2pt]
Fixed features & Ridge & 0.8789 & 0.7182 & 0.7680 & 0.6164 \\
 & Extra Trees & 0.9165 & 0.8534 & 0.8835 & 0.7805 \\
 & XGBoost & 0.8713 & 0.8126 & 0.8438 & 0.7388 \\
\addlinespace[2pt]
From scratch & Light residual & 0.9064 & 0.8871 & 0.8883 & 0.8007 \\
 & VGG-style & 0.9582 & 0.9355 & 0.9248 & 0.8392 \\
 & ResNet-18 & 0.9407 & 0.9269 & 0.9192 & 0.8238 \\
 & ConvNeXt V2 & 0.8755 & 0.7920 & 0.8058 & 0.7329 \\
 & Swin V2 & 0.8889 & 0.8524 & 0.8492 & 0.7260 \\
\addlinespace[2pt]
ImageNet & ResNet-18 & 0.9048 & 0.8695 & 0.8889 & 0.8093 \\
 & ConvNeXt-T & 0.9557 & 0.9185 & 0.9229 & 0.8901 \\
 & Swin V2 & 0.9332 & 0.9112 & 0.9091 & 0.8434 \\
\bottomrule\end{tabular*}\end{table}
\clearpage
\begin{table}[H]\centering\caption{\textbf{RetinaMNIST.} Macro AP reference: 0.2000. Development and test scores.}
\footnotesize\setlength{\tabcolsep}{4pt}\renewcommand{\arraystretch}{1.045}
\begin{tabular*}{\linewidth}{@{\extracolsep{\fill}}llrrrr@{}}
\toprule
 & & \multicolumn{2}{c}{Source development} & \multicolumn{2}{c}{Test}\\
\cmidrule(lr){3-4}\cmidrule(l){5-6}
Family & Configuration & AUROC & AP & AUROC & AP\\
\midrule
MedRule & Open-ended 5 & 0.8236 & 0.5623 & 0.7948 & 0.4561 \\
 & Open-ended 12 & 0.8386 & 0.5668 & 0.8018 & 0.4810 \\
 & Open-ended 50 & 0.8261 & 0.5040 & 0.7964 & 0.4912 \\
 & Hypothesis-driven 5 & 0.7857 & 0.4839 & 0.7440 & 0.4350 \\
 & Hypothesis-driven 12 & 0.7985 & 0.4800 & 0.7572 & 0.4198 \\
 & Hypothesis-driven 50 & 0.7973 & 0.5392 & 0.7885 & 0.4422 \\
\addlinespace[2pt]
Fixed features & Ridge & 0.7619 & 0.4281 & 0.7258 & 0.3736 \\
 & Extra Trees & 0.7848 & 0.4278 & 0.6751 & 0.3327 \\
 & XGBoost & 0.7463 & 0.3873 & 0.6999 & 0.3542 \\
\addlinespace[2pt]
From scratch & Light residual & 0.7850 & 0.4308 & 0.7485 & 0.3847 \\
 & VGG-style & 0.7521 & 0.4312 & 0.7516 & 0.3988 \\
 & ResNet-18 & 0.6933 & 0.4197 & 0.7248 & 0.3640 \\
 & ConvNeXt V2 & 0.7873 & 0.4394 & 0.7446 & 0.3957 \\
 & Swin V2 & 0.8345 & 0.5203 & 0.7456 & 0.3936 \\
\addlinespace[2pt]
ImageNet & ResNet-18 & 0.8012 & 0.4781 & 0.8144 & 0.5064 \\
 & ConvNeXt-T & 0.8586 & 0.5759 & 0.8408 & 0.5378 \\
 & Swin V2 & 0.8798 & 0.6745 & 0.8496 & 0.5452 \\
\bottomrule\end{tabular*}\end{table}
\begin{table}[H]\centering\caption{\textbf{ACDC.} Test AP reference: 0.7200. Development and test scores.}
\footnotesize\setlength{\tabcolsep}{4pt}\renewcommand{\arraystretch}{1.045}
\begin{tabular*}{\linewidth}{@{\extracolsep{\fill}}llrrrr@{}}
\toprule
 & & \multicolumn{2}{c}{Source development} & \multicolumn{2}{c}{Test}\\
\cmidrule(lr){3-4}\cmidrule(l){5-6}
Family & Configuration & AUROC & AP & AUROC & AP\\
\midrule
MedRule & Open-ended 5 & 0.8750 & 0.9686 & 0.8810 & 0.9606 \\
 & Open-ended 12 & 0.7969 & 0.9453 & 0.7758 & 0.9087 \\
 & Open-ended 50 & 0.8438 & 0.9618 & 0.7817 & 0.9271 \\
 & Hypothesis-driven 5 & 0.6875 & 0.9104 & 0.7163 & 0.8744 \\
 & Hypothesis-driven 12 & 0.8594 & 0.9586 & 0.8690 & 0.9531 \\
 & Hypothesis-driven 50 & 0.8438 & 0.9665 & 0.8274 & 0.9235 \\
\addlinespace[2pt]
Fixed features & Ridge & 0.8281 & 0.9482 & 0.8393 & 0.9466 \\
 & Extra Trees & 0.5938 & 0.8709 & 0.6052 & 0.8215 \\
 & XGBoost & 0.6719 & 0.8721 & 0.6944 & 0.8631 \\
\addlinespace[2pt]
From scratch & Light residual & 0.2969 & 0.7254 & 0.5774 & 0.7415 \\
 & VGG-style & 0.7188 & 0.9138 & 0.4246 & 0.6506 \\
 & ResNet-18 & 0.3750 & 0.7283 & 0.4464 & 0.7245 \\
 & MedNeXt & 0.5312 & 0.8423 & 0.7440 & 0.8947 \\
 & Video Swin & 0.5000 & 0.8287 & 0.5992 & 0.7794 \\
 & Slice light residual & 0.2188 & 0.7141 & 0.4980 & 0.7083 \\
 & Slice VGG-style & 0.7969 & 0.9422 & 0.6964 & 0.8771 \\
 & Slice ResNet-18 & 0.7188 & 0.9277 & 0.6488 & 0.8334 \\
 & Slice ConvNeXt V2 & 0.6094 & 0.8447 & 0.6091 & 0.8225 \\
 & Slice Swin V2 & 0.2812 & 0.7280 & 0.4841 & 0.7188 \\
\addlinespace[2pt]
ImageNet & Slice ResNet-18 & 0.5938 & 0.8682 & 0.5972 & 0.7923 \\
 & Slice ConvNeXt-T & 0.6562 & 0.9002 & 0.6627 & 0.8282 \\
 & Slice Swin V2 & 0.7812 & 0.9438 & 0.6667 & 0.8620 \\
\bottomrule\end{tabular*}\end{table}
\clearpage
\begin{table}[H]\centering\caption{\textbf{ISIC 2020.} Test AP reference: 0.0192. Development and test scores.}
\footnotesize\setlength{\tabcolsep}{4pt}\renewcommand{\arraystretch}{1.045}
\begin{tabular*}{\linewidth}{@{\extracolsep{\fill}}llrrrr@{}}
\toprule
 & & \multicolumn{2}{c}{Source development} & \multicolumn{2}{c}{Test}\\
\cmidrule(lr){3-4}\cmidrule(l){5-6}
Family & Configuration & AUROC & AP & AUROC & AP\\
\midrule
MedRule & Open-ended 5 & 0.8522 & 0.1623 & 0.8669 & 0.1434 \\
 & Open-ended 12 & 0.8349 & 0.1120 & 0.8381 & 0.1044 \\
 & Open-ended 50 & 0.8358 & 0.1493 & 0.8817 & 0.1455 \\
 & Hypothesis-driven 5 & 0.8171 & 0.1357 & 0.8506 & 0.1064 \\
 & Hypothesis-driven 12 & 0.8502 & 0.1166 & 0.8705 & 0.1410 \\
 & Hypothesis-driven 50 & 0.8625 & 0.1431 & 0.8557 & 0.1539 \\
\addlinespace[2pt]
Fixed features & Ridge & 0.8170 & 0.0690 & 0.8515 & 0.0984 \\
 & Extra Trees & 0.8229 & 0.0798 & 0.8280 & 0.1143 \\
 & XGBoost & 0.8390 & 0.0855 & 0.8461 & 0.1264 \\
\addlinespace[2pt]
From scratch & Light residual & 0.8006 & 0.1106 & 0.8691 & 0.1791 \\
 & VGG-style & 0.8237 & 0.0626 & 0.8628 & 0.1314 \\
 & ResNet-18 & 0.8154 & 0.0950 & 0.8736 & 0.1548 \\
 & ConvNeXt V2 & 0.8103 & 0.0974 & 0.8624 & 0.1423 \\
 & Swin V2 & 0.8151 & 0.1069 & 0.8617 & 0.1387 \\
\addlinespace[2pt]
ImageNet & ResNet-18 & 0.7505 & 0.1312 & 0.7940 & 0.1778 \\
 & ConvNeXt-T & 0.8653 & 0.2204 & 0.8813 & 0.1822 \\
 & Swin V2 & 0.8618 & 0.2360 & 0.8793 & 0.2268 \\
\bottomrule\end{tabular*}\end{table}
\begin{table}[H]\centering\caption{\textbf{STOIC2021.} Test AP reference: 0.6025. Development and test scores.}
\footnotesize\setlength{\tabcolsep}{4pt}\renewcommand{\arraystretch}{1.045}
\begin{tabular*}{\linewidth}{@{\extracolsep{\fill}}llrrrr@{}}
\toprule
 & & \multicolumn{2}{c}{Source development} & \multicolumn{2}{c}{Test}\\
\cmidrule(lr){3-4}\cmidrule(l){5-6}
Family & Configuration & AUROC & AP & AUROC & AP\\
\midrule
MedRule & Open-ended 5 & 0.7811 & 0.8189 & 0.7709 & 0.8089 \\
 & Open-ended 12 & 0.7765 & 0.8276 & 0.7339 & 0.7920 \\
 & Open-ended 50 & 0.7452 & 0.7954 & 0.7701 & 0.7925 \\
 & Hypothesis-driven 5 & 0.7656 & 0.8255 & 0.7439 & 0.7910 \\
 & Hypothesis-driven 12 & 0.7408 & 0.8140 & 0.7279 & 0.7893 \\
 & Hypothesis-driven 50 & 0.6596 & 0.7591 & 0.7033 & 0.7766 \\
\addlinespace[2pt]
Fixed features & Ridge & 0.6665 & 0.7580 & 0.6591 & 0.7271 \\
 & Extra Trees & 0.6518 & 0.7330 & 0.6252 & 0.7043 \\
 & XGBoost & 0.6609 & 0.7594 & 0.6265 & 0.7066 \\
\addlinespace[2pt]
From scratch & Light residual & 0.7067 & 0.7566 & 0.6519 & 0.7133 \\
 & VGG-style & 0.7364 & 0.8229 & 0.7286 & 0.7918 \\
 & ResNet-18 & 0.6930 & 0.7603 & 0.6573 & 0.7132 \\
 & MedNeXt & 0.6025 & 0.7057 & 0.6496 & 0.7253 \\
 & Video Swin & 0.6768 & 0.7470 & 0.6681 & 0.7301 \\
 & Slice light residual & 0.6568 & 0.7368 & 0.6553 & 0.7167 \\
 & Slice VGG-style & 0.7722 & 0.8149 & 0.7630 & 0.8121 \\
 & Slice ResNet-18 & 0.6783 & 0.7455 & 0.7160 & 0.7714 \\
 & Slice ConvNeXt V2 & 0.6758 & 0.7709 & 0.6745 & 0.7329 \\
 & Slice Swin V2 & 0.6420 & 0.7189 & 0.6356 & 0.7143 \\
\addlinespace[2pt]
ImageNet & Slice ResNet-18 & 0.7830 & 0.8393 & 0.7690 & 0.8118 \\
 & Slice ConvNeXt-T & 0.8106 & 0.8711 & 0.8094 & 0.8273 \\
 & Slice Swin V2 & 0.8209 & 0.8769 & 0.8176 & 0.8218 \\
\bottomrule\end{tabular*}\end{table}
\clearpage
\begin{table}[H]\centering\caption{\textbf{Montgomery.} Test AP reference: 0.4203. External transfer from Shenzhen. Development scores refer to the source.}
\footnotesize\setlength{\tabcolsep}{4pt}\renewcommand{\arraystretch}{1.045}
\begin{tabular*}{\linewidth}{@{\extracolsep{\fill}}llrrrr@{}}
\toprule
 & & \multicolumn{2}{c}{Source development} & \multicolumn{2}{c}{Test}\\
\cmidrule(lr){3-4}\cmidrule(l){5-6}
Family & Configuration & AUROC & AP & AUROC & AP\\
\midrule
MedRule & Open-ended 5 & 0.8433 & 0.8514 & 0.6851 & 0.6173 \\
 & Open-ended 12 & 0.8768 & 0.8877 & 0.7082 & 0.6506 \\
 & Open-ended 50 & 0.8223 & 0.8344 & 0.5830 & 0.4996 \\
 & Hypothesis-driven 5 & 0.8365 & 0.8416 & 0.6026 & 0.4935 \\
 & Hypothesis-driven 12 & 0.8255 & 0.8069 & 0.6237 & 0.5767 \\
 & Hypothesis-driven 50 & 0.8205 & 0.8141 & 0.6627 & 0.5993 \\
\addlinespace[2pt]
Fixed features & Ridge & 0.7742 & 0.7955 & 0.5662 & 0.5538 \\
 & Extra Trees & 0.7877 & 0.8030 & 0.5353 & 0.4293 \\
 & XGBoost & 0.7785 & 0.7936 & 0.4819 & 0.3960 \\
\addlinespace[2pt]
From scratch & Light residual & 0.8205 & 0.8376 & 0.5315 & 0.4922 \\
 & VGG-style & 0.8871 & 0.8945 & 0.6425 & 0.5002 \\
 & ResNet-18 & 0.8116 & 0.8126 & 0.6073 & 0.5401 \\
 & ConvNeXt V2 & 0.8212 & 0.8646 & 0.5302 & 0.4689 \\
 & Swin V2 & 0.8462 & 0.8358 & 0.4776 & 0.4246 \\
\addlinespace[2pt]
ImageNet & ResNet-18 & 0.8800 & 0.8643 & 0.8065 & 0.7065 \\
 & ConvNeXt-T & 0.9003 & 0.8997 & 0.8427 & 0.7972 \\
 & Swin V2 & 0.8935 & 0.8835 & 0.7468 & 0.6970 \\
\bottomrule\end{tabular*}\end{table}
\begin{table}[H]\centering\caption{\textbf{Sunnybrook.} Test AP reference: 0.8000. External transfer from ACDC. Development scores refer to the source.}
\footnotesize\setlength{\tabcolsep}{4pt}\renewcommand{\arraystretch}{1.045}
\begin{tabular*}{\linewidth}{@{\extracolsep{\fill}}llrrrr@{}}
\toprule
 & & \multicolumn{2}{c}{Source development} & \multicolumn{2}{c}{Test}\\
\cmidrule(lr){3-4}\cmidrule(l){5-6}
Family & Configuration & AUROC & AP & AUROC & AP\\
\midrule
MedRule & Open-ended 5 & 0.8750 & 0.9686 & 0.3858 & 0.7301 \\
 & Open-ended 12 & 0.7969 & 0.9453 & 0.5340 & 0.8457 \\
 & Open-ended 50 & 0.8438 & 0.9618 & 0.5895 & 0.8775 \\
 & Hypothesis-driven 5 & 0.6875 & 0.9104 & 0.6080 & 0.8531 \\
 & Hypothesis-driven 12 & 0.8594 & 0.9586 & 0.5648 & 0.8472 \\
 & Hypothesis-driven 50 & 0.8438 & 0.9665 & 0.2932 & 0.7259 \\
\addlinespace[2pt]
Fixed features & Ridge & 0.8281 & 0.9482 & 0.4074 & 0.8117 \\
 & Extra Trees & 0.5938 & 0.8709 & 0.6451 & 0.8882 \\
 & XGBoost & 0.6719 & 0.8721 & 0.7284 & 0.9025 \\
\addlinespace[2pt]
From scratch & Light residual & 0.2969 & 0.7254 & 0.5833 & 0.8531 \\
 & VGG-style & 0.7188 & 0.9138 & 0.6636 & 0.8859 \\
 & ResNet-18 & 0.3750 & 0.7283 & 0.5525 & 0.8558 \\
 & MedNeXt & 0.5312 & 0.8423 & 0.6111 & 0.8805 \\
 & Video Swin & 0.5000 & 0.8287 & 0.6481 & 0.8830 \\
 & Slice light residual & 0.2188 & 0.7141 & 0.5216 & 0.7885 \\
 & Slice VGG-style & 0.7969 & 0.9422 & 0.5679 & 0.8683 \\
 & Slice ResNet-18 & 0.7188 & 0.9277 & 0.5864 & 0.7947 \\
 & Slice ConvNeXt V2 & 0.6094 & 0.8447 & 0.5093 & 0.8059 \\
 & Slice Swin V2 & 0.2812 & 0.7280 & 0.4722 & 0.7900 \\
\addlinespace[2pt]
ImageNet & Slice ResNet-18 & 0.5938 & 0.8682 & 0.7716 & 0.9200 \\
 & Slice ConvNeXt-T & 0.6562 & 0.9002 & 0.4815 & 0.8196 \\
 & Slice Swin V2 & 0.7812 & 0.9438 & 0.5895 & 0.8449 \\
\bottomrule\end{tabular*}\end{table}
\clearpage
\begin{table}[H]\centering\caption{\textbf{RICORD.} Test AP reference: 0.4846. External transfer from STOIC2021. Development scores refer to the source.}
\footnotesize\setlength{\tabcolsep}{4pt}\renewcommand{\arraystretch}{1.045}
\begin{tabular*}{\linewidth}{@{\extracolsep{\fill}}llrrrr@{}}
\toprule
 & & \multicolumn{2}{c}{Source development} & \multicolumn{2}{c}{Test}\\
\cmidrule(lr){3-4}\cmidrule(l){5-6}
Family & Configuration & AUROC & AP & AUROC & AP\\
\midrule
MedRule & Open-ended 5 & 0.7811 & 0.8189 & 0.7831 & 0.7920 \\
 & Open-ended 12 & 0.7765 & 0.8276 & 0.7639 & 0.7517 \\
 & Open-ended 50 & 0.7452 & 0.7954 & 0.7812 & 0.7743 \\
 & Hypothesis-driven 5 & 0.7656 & 0.8255 & 0.7922 & 0.7971 \\
 & Hypothesis-driven 12 & 0.7408 & 0.8140 & 0.7493 & 0.7148 \\
 & Hypothesis-driven 50 & 0.6596 & 0.7591 & 0.7605 & 0.7793 \\
\addlinespace[2pt]
Fixed features & Ridge & 0.6665 & 0.7580 & 0.6459 & 0.5915 \\
 & Extra Trees & 0.6518 & 0.7330 & 0.5561 & 0.5316 \\
 & XGBoost & 0.6609 & 0.7594 & 0.5497 & 0.5589 \\
\addlinespace[2pt]
From scratch & Light residual & 0.7067 & 0.7566 & 0.6863 & 0.6571 \\
 & VGG-style & 0.7364 & 0.8229 & 0.7499 & 0.7515 \\
 & ResNet-18 & 0.6930 & 0.7603 & 0.7022 & 0.6819 \\
 & MedNeXt & 0.6025 & 0.7057 & 0.6857 & 0.6757 \\
 & Video Swin & 0.6768 & 0.7470 & 0.7277 & 0.7087 \\
 & Slice light residual & 0.6568 & 0.7368 & 0.6751 & 0.6537 \\
 & Slice VGG-style & 0.7722 & 0.8149 & 0.7646 & 0.7793 \\
 & Slice ResNet-18 & 0.6783 & 0.7455 & 0.7680 & 0.7805 \\
 & Slice ConvNeXt V2 & 0.6758 & 0.7709 & 0.7208 & 0.6865 \\
 & Slice Swin V2 & 0.6420 & 0.7189 & 0.6580 & 0.6605 \\
\addlinespace[2pt]
ImageNet & Slice ResNet-18 & 0.7830 & 0.8393 & 0.7300 & 0.7879 \\
 & Slice ConvNeXt-T & 0.8106 & 0.8711 & 0.7471 & 0.7658 \\
 & Slice Swin V2 & 0.8209 & 0.8769 & 0.7810 & 0.7907 \\
\bottomrule\end{tabular*}\end{table}

\begin{table}[!htbp]
\caption{\textbf{ImageNet reference and MedRule differences.} The reference column reports the test score of the fine-tuned network with the highest source development AUROC. Each remaining column is MedRule minus this reference in percentage points, calculated before rounding. The network choice remains fixed for both metrics and for transfer.}
\footnotesize\setlength{\tabcolsep}{4pt}
\begin{tabular*}{\linewidth}{@{\extracolsep{\fill}}lrrrrrrr@{}}
\toprule
& & \multicolumn{3}{c}{Open-ended} & \multicolumn{3}{c}{Hypothesis-driven}\\
\cmidrule(lr){3-5}\cmidrule(l){6-8}
Cohort & Reference & 5 & 12 & 50 & 5 & 12 & 50\\
\midrule\multicolumn{8}{@{}l}{\textit{AUROC}}\\
Shenzhen & 0.928 & $-3.2$ & $-3.4$ & $-3.1$ & $-5.7$ & $-2.8$ & $-8.0$ \\
PneumoniaMNIST & 0.981 & $-1.9$ & $-1.3$ & $-1.8$ & $-2.8$ & $-2.8$ & $-2.4$ \\
BreastMNIST & 0.923 & $-0.2$ & $-3.9$ & $-3.2$ & $-6.6$ & $-6.1$ & $-3.7$ \\
RetinaMNIST & 0.850 & $-5.5$ & $-4.8$ & $-5.3$ & $-10.6$ & $-9.2$ & $-6.1$ \\
ACDC & 0.667 & $+21.4$ & $+10.9$ & $+11.5$ & $+5.0$ & $+20.2$ & $+16.1$ \\
ISIC 2020 & 0.881 & $-1.4$ & $-4.3$ & $+0.0$ & $-3.1$ & $-1.1$ & $-2.6$ \\
STOIC2021 & 0.818 & $-4.7$ & $-8.4$ & $-4.8$ & $-7.4$ & $-9.0$ & $-11.4$ \\
Montgomery & 0.843 & $-15.8$ & $-13.4$ & $-26.0$ & $-24.0$ & $-21.9$ & $-18.0$ \\
Sunnybrook & 0.590 & $-20.4$ & $-5.6$ & $+0.0$ & $+1.9$ & $-2.5$ & $-29.6$ \\
RICORD & 0.781 & $+0.2$ & $-1.7$ & $+0.0$ & $+1.1$ & $-3.2$ & $-2.1$ \\
\midrule\multicolumn{8}{@{}l}{\textit{Average precision}}\\
Shenzhen & 0.926 & $-2.7$ & $-3.3$ & $-2.8$ & $-6.2$ & $-3.9$ & $-6.7$ \\
PneumoniaMNIST & 0.983 & $-0.8$ & $-0.6$ & $-0.7$ & $-1.5$ & $-1.4$ & $-1.3$ \\
BreastMNIST & 0.890 & $-3.3$ & $-9.0$ & $-10.2$ & $-13.7$ & $-17.1$ & $-9.8$ \\
RetinaMNIST & 0.545 & $-8.9$ & $-6.4$ & $-5.4$ & $-11.0$ & $-12.5$ & $-10.3$ \\
ACDC & 0.862 & $+9.9$ & $+4.7$ & $+6.5$ & $+1.2$ & $+9.1$ & $+6.1$ \\
ISIC 2020 & 0.182 & $-3.9$ & $-7.8$ & $-3.7$ & $-7.6$ & $-4.1$ & $-2.8$ \\
STOIC2021 & 0.822 & $-1.3$ & $-3.0$ & $-2.9$ & $-3.1$ & $-3.3$ & $-4.5$ \\
Montgomery & 0.797 & $-18.0$ & $-14.7$ & $-29.8$ & $-30.4$ & $-22.0$ & $-19.8$ \\
Sunnybrook & 0.845 & $-11.5$ & $+0.1$ & $+3.3$ & $+0.8$ & $+0.2$ & $-11.9$ \\
RICORD & 0.791 & $+0.1$ & $-3.9$ & $-1.6$ & $+0.6$ & $-7.6$ & $-1.1$ \\
\bottomrule
\end{tabular*}
\smallskip\par\footnotesize
Reference models: ConvNeXt-Tiny for Shenzhen, PneumoniaMNIST, BreastMNIST, ISIC 2020 and Montgomery; Swin V2-Tiny for RetinaMNIST and the four volume tasks (all slices). Signed zero represents a difference below 0.05 percentage points in magnitude. External image supervision makes this a contextual comparison.
\end{table}
\clearpage
\clearpage
\begin{figure}[H]
\centering
\includegraphics[width=\linewidth]{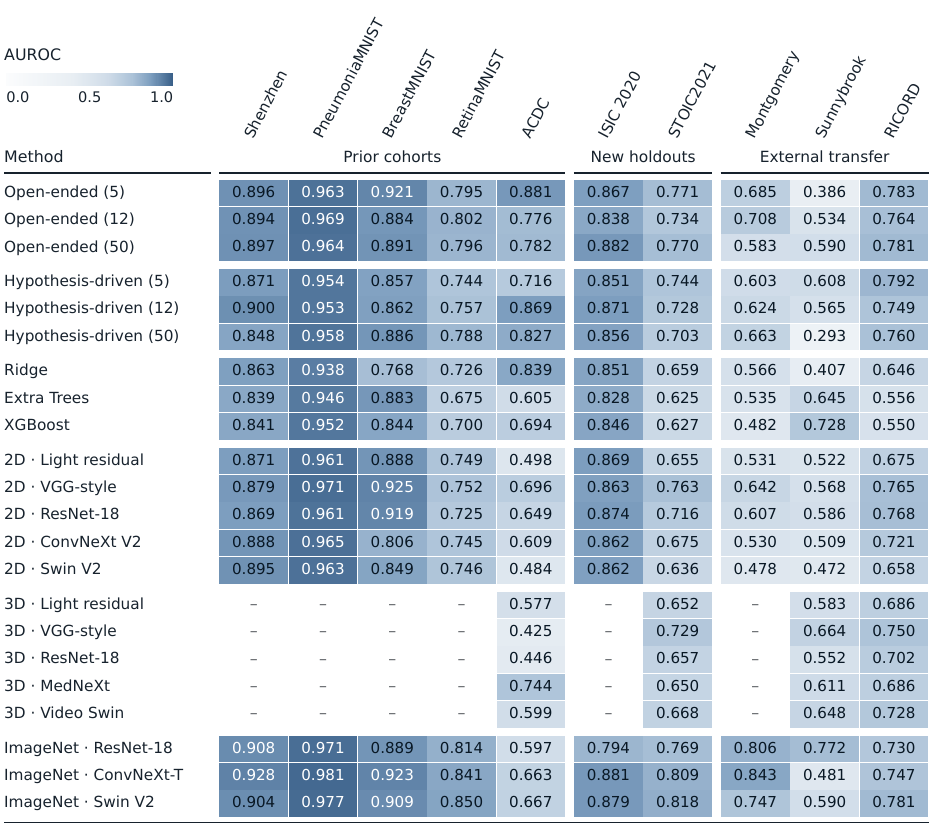}
\caption{Test AUROC for all 190 task--configuration pairs. Columns represent cohorts, and rows represent scoring programs. The six searches are indexed by feedback limit. Two-dimensional networks process all slices on volume tasks; dashes indicate inapplicable native three-dimensional models.}
\end{figure}
\clearpage
\begin{figure}[H]
\centering
\includegraphics[width=\linewidth]{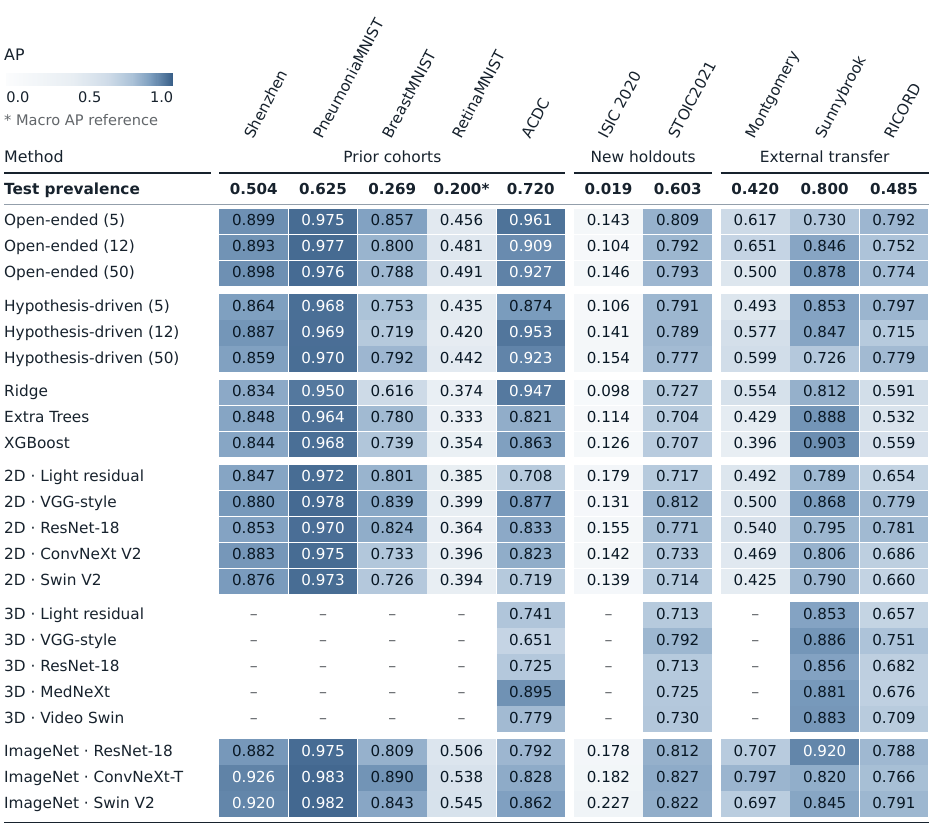}
\caption{Test average precision for all 190 task--configuration pairs. The first row gives test prevalence; the asterisk denotes the mean class prevalence of 0.200 for the five retinal grades. Columns represent cohorts, and rows represent scoring programs. The six searches are indexed by feedback limit. Two-dimensional networks process all slices on volume tasks; dashes indicate inapplicable native three-dimensional models.}
\end{figure}
\clearpage
\begin{figure}[H]
\centering
\includegraphics[width=\linewidth]{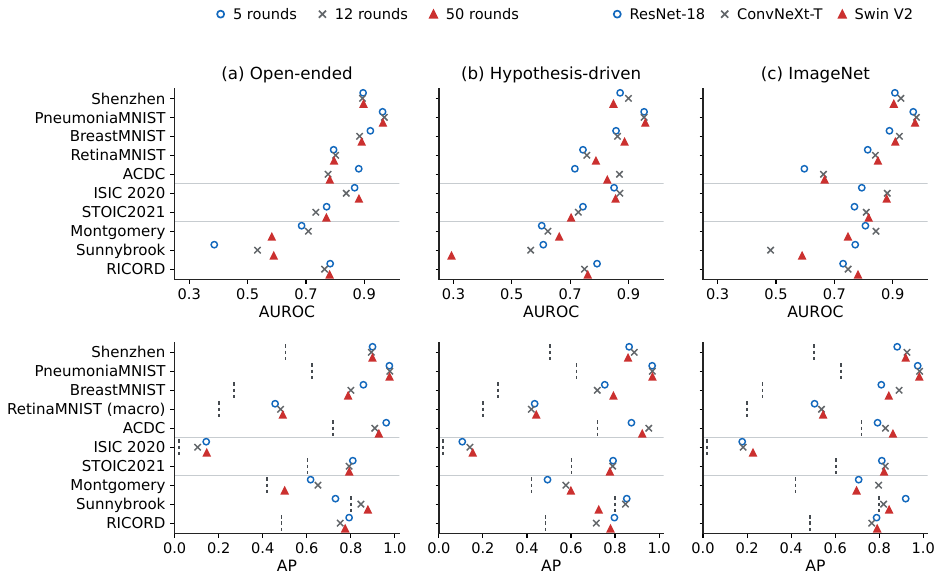}
\caption{MedRule and ImageNet-pretrained reference networks. Short vertical dashes in AP panels mark test prevalence (0.200 for macro AP on RetinaMNIST).}
\end{figure}
\begin{figure}[H]
\centering
\includegraphics[width=\linewidth]{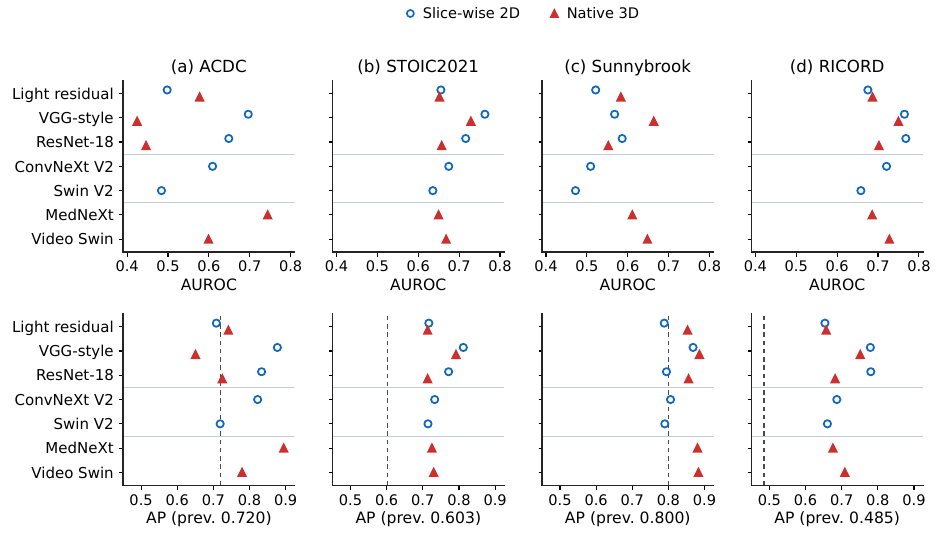}
\caption{Slice-wise and native networks trained from scratch on the four volumetric tasks. Dashed lines and axis labels give test prevalence for AP. Architecture sets differ.}
\end{figure}
\clearpage
\begin{figure}[H]
\centering
\includegraphics[width=.92\linewidth]{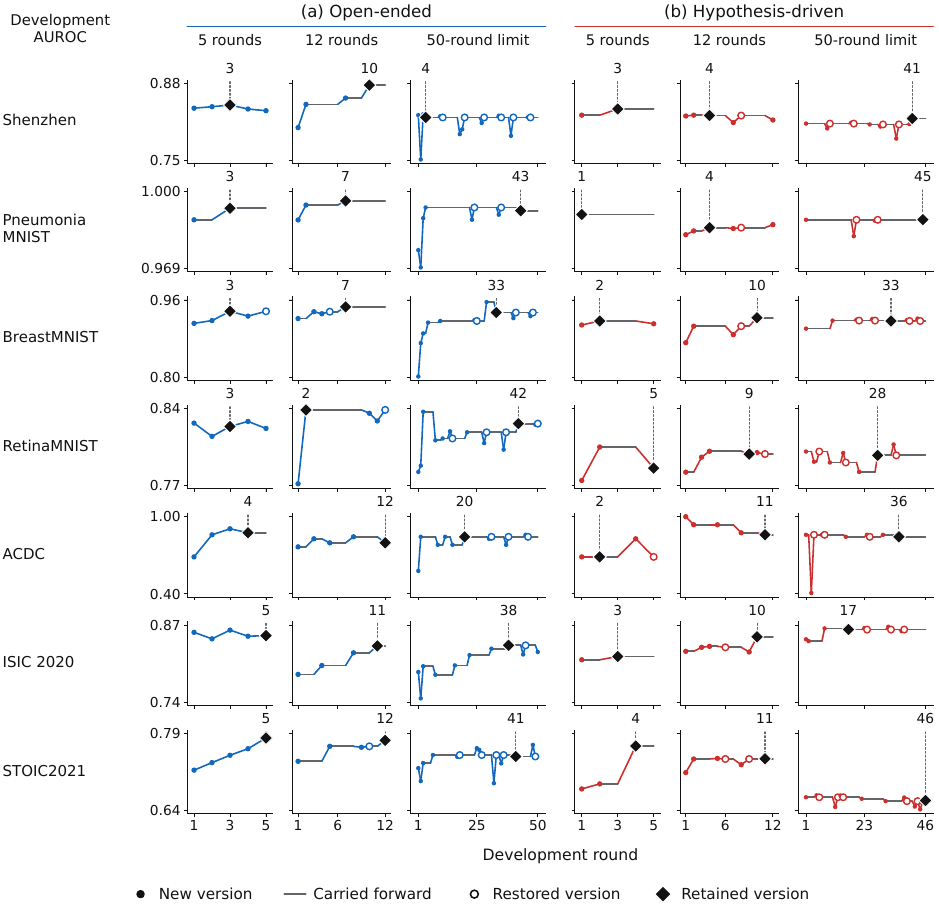}
\caption{Development AUROC across all 910 task--round records. Each row represents a source cohort. Filled circles mark new versions, gray segments unchanged versions and open circles restored versions. Diamonds identify the first report of each retained version.}
\end{figure}
\begin{figure}[H]
\centering
\includegraphics[width=.98\linewidth]{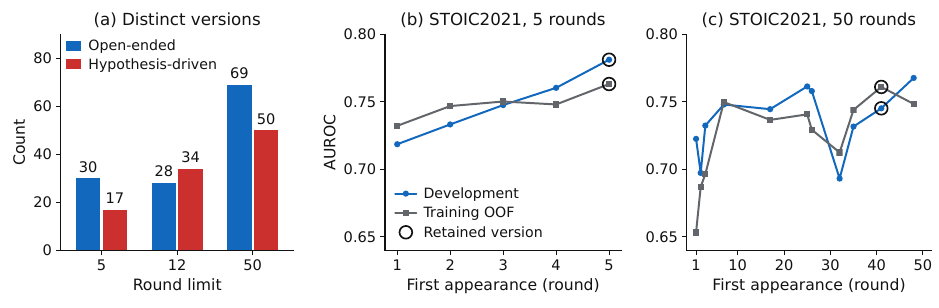}
\caption{(a) Distinct recorded versions across seven tasks, including changes of classifier. (b,c) Development and out-of-fold (OOF) training AUROC for the open-ended STOIC2021 searches with limits of 5 and 50 rounds. Each version is plotted once, at its first appearance. Rings mark the versions retained from rounds 5 and 41, respectively.}
\end{figure}
\clearpage
\begin{figure}[H]
\centering\includegraphics[width=.965\linewidth]{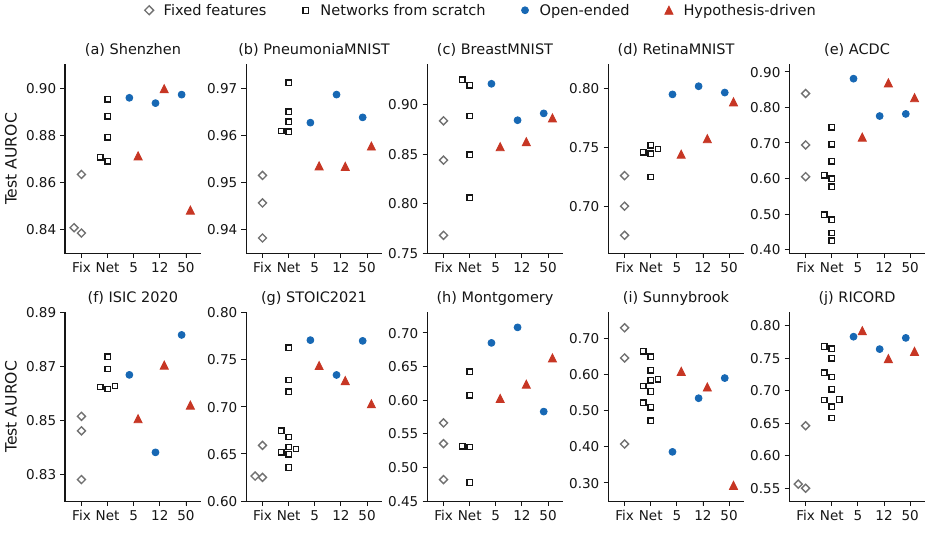}
\caption{Test AUROC for all models trained without external image weights. Fix denotes fixed features, Net denotes networks trained from scratch and the remaining positions denote feedback limits. Vertical scales vary by cohort.}
\end{figure}
\begin{figure}[H]
\centering\includegraphics[width=.965\linewidth]{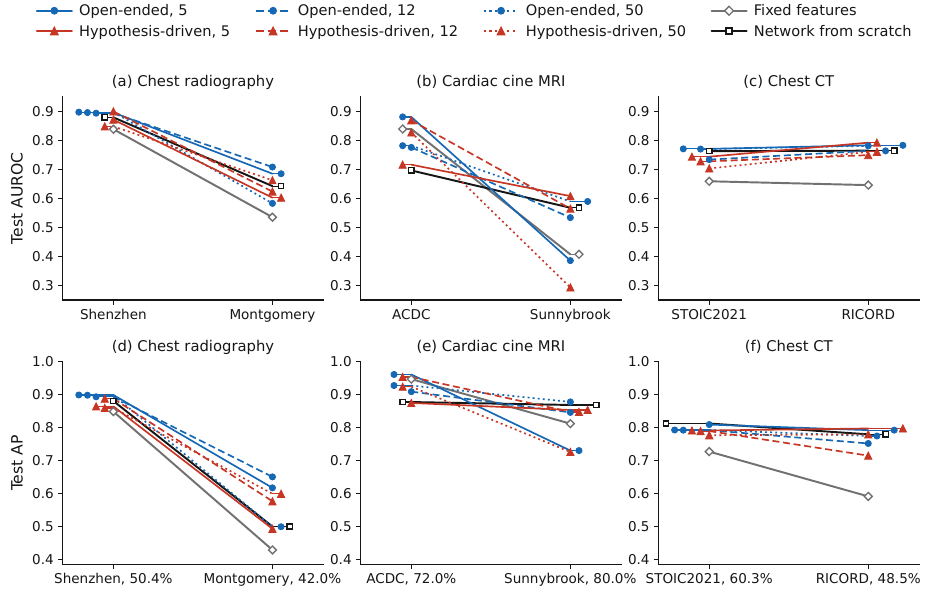}
\caption{Source and external test AUROC (a--c) and average precision (d--f). Each line joins the same frozen program. Percentages beside the cohort names in (d--f) indicate test prevalence. The references are the source development choices.}
\end{figure}

\end{document}